%% file: main.tex
\documentclass[10pt,twocolumn,letterpaper]{article}

\usepackage[pagenumbers]{cvpr} 
\usepackage[font=small,labelfont=bf]{caption}
\input{preamble}
\definecolor{cvprblue}{rgb}{0.21,0.49,0.74}
\usepackage[pagebackref,breaklinks,colorlinks,allcolors=cvprblue]{hyperref}

\usepackage{booktabs}
\usepackage{multirow}
\usepackage{makecell}
\usepackage{array}
\usepackage{graphicx}
\usepackage{xcolor}
\usepackage{colortbl}
\usepackage{cuted}
\definecolor{GTBest}{HTML}{A61C00}
\definecolor{GTSecond}{HTML}{185ABD}

\definecolor{GTShade}{gray}{0.95}

\newcommand{\GTfirst}[1]{%
  \textcolor{GTBest}{#1\textsuperscript{1}}%
}
\newcommand{\GTsecond}[1]{%
  \textcolor{GTSecond}{#1\textsuperscript{2}}%
}

\newcommand{\GTpair}[2]{\mbox{#1\,/\,#2}}

\providecommand{\GTheadA}{}
\providecommand{\GTheadR}{}

\renewcommand{\GTheadA}{ATE / ARE}
\renewcommand{\GTheadR}{RPE$_{1s}$ / RRE$_{1s}$}

\newcommand{\subtitle}[1]{{\noindent}{\textbf{#1}}}

\def\confName{CVPR}
\def\confYear{2027}

\title{CoKIO: Command-Conditioned Kinematic-Inertial Odometry with Visual Fusion for Quadruped Robots}

\author{
Yang Ren$^{1,2}$ \quad
Nianjin Ye$^{2}$ \quad
Haipeng Li$^{3}$ \quad
Bo Yang$^{4}$ \\
Hai Jiang$^{1}$ \quad
Menglong Yang$^{1}$ \quad
Wei Li$^{1}$ \quad
Lanpeng Jia$^{2}$ \quad
Ping Tan$^{3}$ \\[0.5em]
\small $^{1}$School of Aeronautics and Astronautics, Sichuan University \quad
$^{2}$Sichuan Changhong Electric Co., Ltd. \\
\small $^{3}$Hong Kong University of Science and Technology \quad
$^{4}$University of Electronic Science and Technology of China \\[0.4em]
{\tt\small renyang@stu.scu.edu.cn, nianjin.ye@changhong.com}
}

\begin{document}
\maketitle

\begin{strip}
\centering
\includegraphics[width=\linewidth]{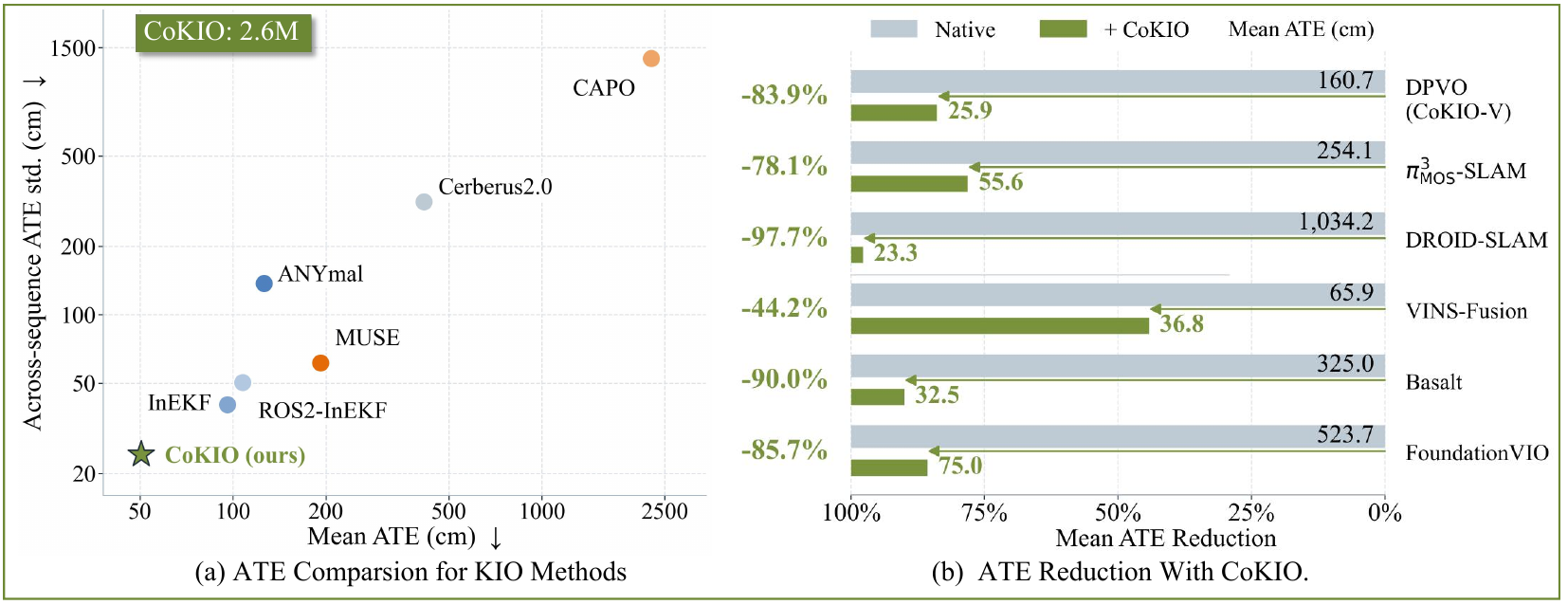}
\captionsetup{hypcap=false}
\captionof{figure}{(a) Each marker represents a KIO method, including CAPO~\cite{CAPO}, Cerberus 2.0~\cite{Cerberus2}, MUSE~\cite{MUSE}, InEKF~\cite{inekf}, the built-in state estimator of ANYmal~\cite{ANYmal}, and our CoKIO, with mean absolute trajectory error (ATE) on the horizontal axis and across-sequence ATE standard deviation on the vertical axis, both in centimeters on logarithmic scales. ROS2-InEKF denotes a ROS 2 implementation of InEKF. (b) Gray and green bars denote native VO and VIO backends and their CoKIO-augmented variants, respectively. Bar lengths are normalized to each native backend's mean ATE, while the reversed horizontal axis indicates the reduction at each bar's endpoint. Numerical labels report mean ATE in centimeters, and green percentages indicate relative reductions. Native monocular VO baselines use Sim(3) alignment, while CoKIO-augmented methods and native VIO baselines use SE(3) alignment.}
\captionsetup{hypcap=true}
\label{fig:teaser}%
\end{strip}

\input{sec/0_abstract}    
\input{sec/1_intro}

\input{sec/2_related}
\input{sec/3_method}
\input{sec/4_exp}
\input{sec/5_conclusion}
\input{sec/llm}
{
    \small
    \bibliographystyle{ieeenat_fullname}
    \bibliography{main}
}


\end{document}


\maketitle

\begin{table*}[!t]
\centering
\caption{Results on six GrandTour trajectories~\cite{GrandTour}. The three row groups are standalone learned IO/KIO, monocular VO with learned motion priors, and stereo VLIO, respectively. AirIO$^{\dagger}$~\cite{airio}, TLIO~\cite{Tlio}, and SSIO~\cite{ssio} use IMU measurements only, while Contact~\cite{Contact}, DCE~\cite{DCE}, and CoKIO additionally use proprioceptive measurements. Cerberus~\cite{Cerberus} uses stereo images, proprioceptive measurements, and IMU measurements. Each pair of columns reports ATE (cm) / ARE ($^\circ$) and RPE$_{1\mathrm{s}}$ (cm) / RRE$_{1\mathrm{s}}$ ($^\circ$). Lower is better. Within standalone learned IO/KIO, \GTfirst{red} and \GTsecond{blue} indicate the best and second-best values. Across all methods, \textbf{bold} and \underline{underline} indicate the best and second-best values. }
\label{tab:grandtour_learned_priors}
\begingroup
\fontsize{8}{9.6}\selectfont
\setlength{\tabcolsep}{2pt}
\renewcommand{\arraystretch}{1.12}
\resizebox{\textwidth}{!}{%
\begin{tabular}{@{}l*{6}{c@{\hspace{3pt}}c}@{}}
\toprule
Methods & \multicolumn{2}{c}{GRI-1} & \multicolumn{2}{c}{ETH-1} & \multicolumn{2}{c}{ARC-1} & \multicolumn{2}{c}{SNOW-1} & \multicolumn{2}{c}{K\"{A}B-3} & \multicolumn{2}{c}{HEAP-1} \\
\cmidrule(lr){2-3}\cmidrule(lr){4-5}\cmidrule(lr){6-7}\cmidrule(lr){8-9}\cmidrule(lr){10-11}\cmidrule(lr){12-13}
 & \GTheadA & \GTheadR & \GTheadA & \GTheadR & \GTheadA & \GTheadR & \GTheadA & \GTheadR & \GTheadA & \GTheadR & \GTheadA & \GTheadR \\
\midrule
AirIO$^{\dagger}$~\cite{airio}
 & \GTpair{\GTsecond{145.4}}{\GTsecond{2.15}} & \GTpair{7.3}{\underline{\GTsecond{0.15}}}
 & \GTpair{272.0}{3.42} & \GTpair{7.5}{\underline{\GTsecond{0.17}}}
 & \GTpair{138.6}{2.01} & \GTpair{\GTsecond{5.6}}{\underline{\GTsecond{0.17}}}
 & \GTpair{131.0}{10.73} & \GTpair{\GTsecond{11.1}}{\textbf{\GTfirst{0.51}}}
 & \GTpair{335.3}{3.35} & \GTpair{6.3}{\underline{\GTsecond{0.14}}}
 & \GTpair{136.1}{\GTsecond{2.36}} & \GTpair{\GTsecond{5.1}}{\GTsecond{0.15}} \\
Contact~\cite{Contact}
 & \GTpair{2763.3}{119.64} & \GTpair{26.2}{1.60}
 & \GTpair{1111.8}{46.21} & \GTpair{25.8}{1.20}
 & \GTpair{1759.0}{63.19} & \GTpair{23.0}{1.51}
 & \GTpair{271.2}{33.14} & \GTpair{17.8}{0.77}
 & \GTpair{3292.0}{63.00} & \GTpair{26.1}{1.64}
 & \GTpair{1214.0}{163.31} & \GTpair{21.4}{1.66} \\
TLIO~\cite{Tlio}
 & \GTpair{160.7}{3.02} & \GTpair{\GTsecond{6.9}}{0.16}
 & \GTpair{156.3}{\GTsecond{1.94}} & \GTpair{\GTsecond{6.8}}{\underline{\GTsecond{0.17}}}
 & \GTpair{\GTsecond{69.5}}{\GTfirst{1.41}} & \GTpair{7.6}{0.19}
 & \GTpair{\GTsecond{73.3}}{\GTsecond{7.85}} & \GTpair{11.5}{\GTsecond{0.55}}
 & \GTpair{\GTsecond{235.2}}{\GTsecond{2.57}} & \GTpair{\GTsecond{6.1}}{\underline{\GTsecond{0.14}}}
 & \GTpair{\GTsecond{103.1}}{2.37} & \GTpair{6.5}{\GTsecond{0.15}} \\
SSIO~\cite{ssio}
 & \GTpair{603.2}{12.46} & \GTpair{14.4}{\underline{\GTsecond{0.15}}}
 & \GTpair{\GTsecond{150.2}}{12.41} & \GTpair{13.8}{\underline{\GTsecond{0.17}}}
 & \GTpair{537.5}{22.03} & \GTpair{15.3}{\underline{\GTsecond{0.17}}}
 & \GTpair{100.2}{31.37} & \GTpair{14.0}{\textbf{\GTfirst{0.51}}}
 & \GTpair{784.9}{10.70} & \GTpair{13.9}{\underline{\GTsecond{0.14}}}
 & \GTpair{362.8}{11.80} & \GTpair{13.8}{\GTsecond{0.15}} \\
DCE~\cite{DCE}
 & \GTpair{6295.3}{88.63} & \GTpair{439.0}{1.64}
 & \GTpair{2631.9}{71.97} & \GTpair{137.6}{1.35}
 & \GTpair{6763.6}{97.91} & \GTpair{178.3}{1.64}
 & \GTpair{3287.9}{109.46} & \GTpair{1412.6}{2.45}
 & \GTpair{7258.5}{89.41} & \GTpair{225.8}{1.33}
 & \GTpair{4048.7}{76.72} & \GTpair{205.1}{1.63} \\
\rowcolor{GTShade}
\textbf{Ours}
 & \GTpair{\GTfirst{57.3}}{\GTfirst{1.47}} & \GTpair{\underline{\GTfirst{3.1}}}{\textbf{\GTfirst{0.13}}}
 & \GTpair{\GTfirst{21.6}}{\underline{\GTfirst{0.95}}} & \GTpair{\GTfirst{2.3}}{\textbf{\GTfirst{0.14}}}
 & \GTpair{\GTfirst{57.9}}{\GTsecond{1.52}} & \GTpair{\GTfirst{2.7}}{\textbf{\GTfirst{0.14}}}
 & \GTpair{\GTfirst{48.5}}{\GTfirst{4.61}} & \GTpair{\GTfirst{9.7}}{\textbf{\GTfirst{0.51}}}
 & \GTpair{\GTfirst{93.8}}{\GTfirst{2.15}} & \GTpair{\GTfirst{2.1}}{\textbf{\GTfirst{0.11}}}
 & \GTpair{\GTfirst{23.7}}{\GTfirst{2.30}} & \GTpair{\GTfirst{2.1}}{\textbf{\GTfirst{0.13}}} \\
\midrule
DPVO + AirIO$^{\dagger}$
 & \GTpair{147.8}{1.17} & \GTpair{5.8}{0.25}
 & \GTpair{244.8}{1.14} & \GTpair{5.0}{0.31}
 & \GTpair{133.4}{1.59} & \GTpair{4.5}{0.23}
 & \GTpair{117.0}{4.74} & \GTpair{10.2}{\underline{0.52}}
 & \GTpair{277.6}{\textbf{1.05}} & \GTpair{6.0}{0.20}
 & \GTpair{116.2}{1.12} & \GTpair{4.2}{0.16} \\
DPVO + TLIO
 & \GTpair{124.5}{1.04} & \GTpair{4.8}{0.25}
 & \GTpair{122.3}{1.24} & \GTpair{3.0}{0.31}
 & \GTpair{50.7}{1.69} & \GTpair{2.5}{0.23}
 & \GTpair{155.6}{5.95} & \GTpair{12.2}{0.54}
 & \GTpair{151.2}{\underline{1.13}} & \GTpair{3.9}{0.20}
 & \GTpair{84.1}{1.55} & \GTpair{3.7}{0.16} \\
DPVO + SSIO
 & \GTpair{159.6}{2.35} & \GTpair{7.0}{0.26}
 & \GTpair{81.0}{7.51} & \GTpair{6.5}{0.32}
 & \GTpair{204.4}{5.79} & \GTpair{6.8}{0.25}
 & \GTpair{154.4}{6.44} & \GTpair{12.2}{\underline{0.52}}
 & \GTpair{163.4}{2.27} & \GTpair{4.3}{0.20}
 & \GTpair{90.2}{1.87} & \GTpair{4.9}{0.17} \\
DPVO + Contact
 & \GTpair{737.8}{23.08} & \GTpair{20.9}{0.58}
 & \GTpair{929.7}{2.54} & \GTpair{18.8}{0.35}
 & \GTpair{649.7}{18.00} & \GTpair{18.2}{0.68}
 & \GTpair{210.6}{\underline{3.06}} & \GTpair{14.0}{0.53}
 & \GTpair{1010.7}{8.93} & \GTpair{21.2}{0.36}
 & \GTpair{486.3}{5.27} & \GTpair{16.4}{0.26} \\
DPVO + DCE
 & \GTpair{1783.5}{11.21} & \GTpair{64.0}{0.50}
 & \GTpair{818.5}{54.13} & \GTpair{76.3}{0.72}
 & \GTpair{3996.4}{89.88} & \GTpair{634.6}{6.28}
 & \GTpair{594.8}{144.85} & \GTpair{369.1}{0.57}
 & \GTpair{2253.8}{4.72} & \GTpair{29.9}{0.46}
 & \GTpair{406.1}{5.50} & \GTpair{23.6}{0.26} \\
DROID + AirIO$^{\dagger}$
 & \GTpair{143.4}{\underline{1.01}} & \GTpair{6.9}{0.23}
 & \GTpair{262.6}{2.96} & \GTpair{6.5}{0.30}
 & \GTpair{357.0}{2.80} & \GTpair{18.5}{0.31}
 & \GTpair{97.5}{4.90} & \GTpair{10.3}{\underline{0.52}}
 & \GTpair{329.1}{2.63} & \GTpair{6.2}{0.20}
 & \GTpair{105.3}{1.22} & \GTpair{4.9}{0.16} \\
DROID + TLIO
 & \GTpair{94.7}{1.13} & \GTpair{6.5}{0.25}
 & \GTpair{139.6}{1.71} & \GTpair{6.0}{0.31}
 & \GTpair{423.8}{2.72} & \GTpair{40.3}{0.34}
 & \GTpair{76.7}{\textbf{2.21}} & \GTpair{11.0}{0.54}
 & \GTpair{212.9}{2.33} & \GTpair{5.8}{0.22}
 & \GTpair{91.2}{2.04} & \GTpair{6.0}{0.17} \\
DROID + SSIO
 & \GTpair{524.3}{10.31} & \GTpair{14.4}{0.24}
 & \GTpair{124.2}{11.33} & \GTpair{13.4}{0.30}
 & \GTpair{391.3}{20.79} & \GTpair{15.4}{0.27}
 & \GTpair{112.5}{42.11} & \GTpair{14.4}{0.53}
 & \GTpair{728.2}{10.73} & \GTpair{14.7}{0.20}
 & \GTpair{313.2}{10.81} & \GTpair{14.3}{0.16} \\
DROID + Contact
 & \GTpair{2109.7}{83.36} & \GTpair{26.5}{1.51}
 & \GTpair{1121.3}{31.76} & \GTpair{24.6}{1.15}
 & \GTpair{1138.5}{38.65} & \GTpair{21.7}{1.44}
 & \GTpair{162.9}{10.73} & \GTpair{15.3}{0.75}
 & \GTpair{2964.5}{62.25} & \GTpair{25.4}{1.57}
 & \GTpair{1048.5}{155.94} & \GTpair{21.5}{1.62} \\
DROID + DCE
 & \GTpair{2610.1}{17.88} & \GTpair{424.6}{1.74}
 & \GTpair{1442.2}{11.33} & \GTpair{145.7}{1.76}
 & \GTpair{2904.6}{72.45} & \GTpair{162.8}{2.64}
 & \GTpair{6032.9}{158.78} & \GTpair{1497.2}{2.95}
 & \GTpair{3590.9}{86.67} & \GTpair{81.1}{6.89}
 & \GTpair{1982.6}{15.52} & \GTpair{180.8}{1.56} \\
\rowcolor{GTShade}
\textbf{DROID + Ours}
 & \GTpair{\textbf{19.7}}{\textbf{0.51}} & \GTpair{\underline{3.1}}{0.26}
 & \GTpair{\textbf{13.9}}{\textbf{0.83}} & \GTpair{\underline{2.2}}{0.34}
 & \GTpair{\textbf{21.5}}{\textbf{0.84}} & \GTpair{\underline{2.4}}{0.24}
 & \GTpair{47.8}{3.47} & \GTpair{9.7}{\underline{0.52}}
 & \GTpair{\underline{29.0}}{1.38} & \GTpair{\underline{1.9}}{0.22}
 & \GTpair{\textbf{7.8}}{\textbf{0.84}} & \GTpair{\underline{1.7}}{\underline{0.14}} \\
\rowcolor{GTShade}
\textbf{DPVO + Ours}
 & \GTpair{\underline{26.5}}{1.32} & \GTpair{\textbf{2.8}}{0.25}
 & \GTpair{\underline{21.5}}{1.10} & \GTpair{\textbf{1.7}}{0.31}
 & \GTpair{\underline{24.6}}{\underline{1.22}} & \GTpair{\textbf{1.8}}{0.23}
 & \GTpair{\textbf{45.7}}{4.57} & \GTpair{\underline{9.6}}{\underline{0.52}}
 & \GTpair{\textbf{28.6}}{1.15} & \GTpair{\textbf{1.7}}{0.20}
 & \GTpair{\underline{8.8}}{\underline{1.04}} & \GTpair{\textbf{1.5}}{0.16} \\
\midrule
Cerberus(Stereo)~\cite{Cerberus}
 & \GTpair{65.7}{2.50} & \GTpair{3.4}{0.37}
 & \GTpair{59.7}{1.40} & \GTpair{3.7}{0.45}
 & \GTpair{16966.0}{100.61} & \GTpair{1390.3}{1.15}
 & \GTpair{\underline{46.0}}{4.80} & \GTpair{\textbf{9.5}}{0.56}
 & \GTpair{408.4}{6.13} & \GTpair{\underline{1.9}}{0.44}
 & \GTpair{81.9}{2.96} & \GTpair{\textbf{1.5}}{0.31} \\
\bottomrule
\end{tabular}%
}
\endgroup
\end{table*}

This supplementary material provides more details about CoKIO, including comparison with more baselines in Sec.~\ref{More comparison}, computational efficiency in Sec.~\ref{Computational Efficiency}, GrandTour ~\cite{GrandTour} official results in Sec.~\ref{GrandTour Official}, qualitative analysis in Sec.~\ref{qualitative analysis} and videos for GrandTour dataset in Sec.~\ref{Videos}.

\section{Comparison with More Baselines}\label{More comparison}
We further compare CoKIO with learning-based inertial and proprioceptive odometry methods on six GrandTour trajectories. AirIO~\cite{airio}, SSIO~\cite{ssio} and TLIO~\cite{Tlio} use IMU measurements only, whereas Contact~\cite{Contact}, DCE~\cite{DCE}, and CoKIO additionally use proprioceptive measurements. We retrain the five learned baselines on our 32-trajectory GrandTour training split. AirIO$^{\dagger}$ denotes the IMU-only AirIO variant implemented in SSIO~\cite{ssio}, trained for 30 epochs. SSIO~\cite{ssio} is retrained for 120 epochs using its native network and self-supervised loss. TLIO~\cite{Tlio} and Contact~\cite{Contact} are trained for 100 epochs and 30 epochs, respectively, where Contact fits the Gaussian mixture model, and uses online contact estimation with an error-state Kalman filter during evaluation. DCE~\cite{DCE} trains the released contact CNN for 30 epochs and supplies its contact estimates to InEKF. Moreover, to evaluate the usefulness of the resulting motion estimates for visual odometry, we integrate each learned baseline with both DPVO~\cite{DPVO} and DROID-SLAM~\cite{DROID-SLAM} using the same motion-prior backend configuration, and compare them with the corresponding CoKIO combinations. All these combinations use the front-center monocular sequence with proprioceptive and ANYmal IMU measurements. Finally, we compare against the original Cerberus~\cite{Cerberus} in its stereo visual-leg-inertial configuration, distinct from the Cerberus 2.0 proprioceptive baseline. Cerberus receives the Alphasense front-left and front-right image sequences, rectified using their calibration and extrinsics, together with joint and ANYmal IMU measurements.

Table~\ref{tab:grandtour_learned_priors} shows that CoKIO achieves the lowest ATE and one-second RPE on all six trajectories among the standalone learned methods, the lowest ARE on five, and the lowest or tied-lowest one-second RRE on all six. Its advantages also transfer to visual odometry, where with either DPVO or DROID-SLAM, CoKIO yields lower ATE and one-second RPE than every alternative learned prior on every trajectory. DROID + CoKIO achieves the lowest overall ATE on four trajectories, while DPVO + CoKIO achieves the lowest on the remaining two. Thus, CoKIO provides the most accurate translational estimates among the evaluated learned-prior combinations across both visual backbones. To compare this modular approach with an integrated visual-leg-inertial estimator, we additionally evaluate stereo Cerberus. Despite using monocular images, both CoKIO combinations achieve lower ATE than Cerberus on all six trajectories. These results show that accurate standalone KIO can also serve as an effective component of monocular visual-leg-inertial odometry, retaining its independent utility while improving global trajectory accuracy when combined with visual estimation.

\section{Computational Efficiency}~\label{Computational Efficiency}
Table~\ref{tab:cokio_efficiency} reports the computational cost of CoKIO on desktop and onboard hardware. With 2.60M parameters, CoKIO aggregates 30 overlapping windows into a target pose in 59.1ms on an RTX 4090, 255.8ms on the onboard Orin NX in 15W mode, and 195.8ms on a Jetson AGX Orin in MAXN mode. The corresponding peak CUDA allocations are 107.7, 107.7, and 108.7 MiB, respectively.

\begin{table}[!ht]
    \centering
    \caption{Computational efficiency of CoKIO (2.60M parameters) on GrandTour~\cite{GrandTour}. Time is averaged over 180 measurements per device and includes tensor transfer, inference, and pose aggregation, excluding sensor preprocessing and gyro preintegration. Memory denotes peak PyTorch CUDA allocation. }
    \label{tab:cokio_efficiency}
    \small
    \setlength{\tabcolsep}{4pt}
    \begin{tabular}{lcc}
        \hline
        Device & Mean (ms) & Peak memory (MiB) \\
        \hline
        RTX 4090 & 59.1 & 107.7 \\
        Orin NX 15W & 255.8 & 107.7 \\
        AGX Orin MAXN & 195.8 & 108.7 \\
        \hline
    \end{tabular}
\end{table}

\section{GrandTour Official Results}~\label{GrandTour Official}
We additionally evaluate the methods on the six official GrandTour test trajectories, including SPX-2, SNOW-2, EIG-1, CON-4, ARC-2, and ARC-7. The GrandTour paper reports results with mean and dispersion statistics, whereas the official evaluation website returns scalar ATE and RTE scores for submitted trajectories. To ensure a consistent comparison under the official evaluation protocol, we regenerate the trajectories for all methods and submit them to the official website, rather than directly copying results from the dataset paper. We use the same implementations and, where applicable, trained weights as in our six-trajectory evaluation above. Table~\ref{tab:grandtour_official_test} reports the resulting official RTE and ATE scores in centimeters.

The comparison covers standalone inertial and proprioceptive odometry, monocular VIO, monocular VO, VO with motion priors, and stereo visual-leg-inertial odometry. The standalone baselines include the ANYmal state estimator~\cite{ANYmal}, InEKF~\cite{inekf}, CAPO~\cite{CAPO}, MUSE~\cite{MUSE}, AirIO$^{\dagger}$~\cite{airio}, TLIO~\cite{Tlio}, SSIO~\cite{ssio}, the proprioceptive configuration of Cerberus 2.0~\cite{Cerberus2}, Contact~\cite{Contact}, and DCE~\cite{DCE}. AirIO$^{\dagger}$, TLIO, and SSIO use only inertial measurements, while the remaining standalone methods also exploit proprioceptive information. We further compare with monocular VIO methods ROVIO~\cite{ROVIO}, R-VIO2~\cite{R-VIO2}, OpenVINS~\cite{OpenVINS}, DynaVINS~\cite{DynaVINS}, DBA-Fusion~\cite{DBA-Fusion}, and VINS-Fusion~\cite{VINS-Fusion}, as well as monocular VO methods DPVO~\cite{DPVO} and DROID-SLAM~\cite{DROID-SLAM}. To assess the effectiveness of different motion priors, we combine each visual backbone with InEKF, ROS2-InEKF, AirIO$^{\dagger}$, SSIO, TLIO, Contact, DCE, or CoKIO. Finally, stereo Cerberus~\cite{Cerberus} provides a comparison with an integrated estimator using two cameras, proprioceptive measurements, and an IMU, whereas our visual combinations use a single camera.

Among the standalone methods, CoKIO achieves the lowest ATE on four of the six trajectories and the lowest RTE on two, while ranking among the best two in RTE on every trajectory. Its benefits also extend to visual estimation. For either visual backbone, CoKIO yields lower ATE than every alternative learned prior on all six trajectories. Across all evaluated methods, DROID + CoKIO achieves the lowest ATE on SPX-2, SNOW-2, CON-4, and ARC-7, while DPVO + CoKIO achieves the lowest ATE on EIG-1 and ARC-2. DPVO + CoKIO also achieves the lowest RTE on SPX-2, CON-4, and ARC-2. Compared with stereo Cerberus, DPVO + CoKIO achieves lower ATE on five of the six trajectories, while DROID + CoKIO achieves lower ATE on all six. Cerberus nevertheless achieves the lowest RTE on SNOW-2 and EIG-1.


\begin{table*}[!t]
\centering
\caption{Comparison on the six official GrandTour test trajectories~\cite{GrandTour}. The five row groups are standalone IO/KIO, monocular VIO, monocular VO, monocular VO with motion priors, and stereo VLIO, respectively. Each trajectory reports RTE (cm) and ATE (cm). Lower is better. Within standalone IO/KIO, \GTfirst{red} and \GTsecond{blue} indicate the best and second-best values. Across all methods, \textbf{bold} and \underline{underline} indicate the best and second-best values. `-' denotes unavailable results or an ATE of at least 5000 cm, where both RTE and ATE are omitted. }
\label{tab:grandtour_official_test}
\begingroup
\fontsize{8}{9.6}\selectfont
\setlength{\tabcolsep}{2pt}
\renewcommand{\arraystretch}{1.12}
\resizebox{0.95\textwidth}{!}{%
\begin{tabular}{@{}l*{6}{cc}@{}}
\toprule
Methods & \multicolumn{2}{c}{SPX-2} & \multicolumn{2}{c}{SNOW-2} & \multicolumn{2}{c}{EIG-1} & \multicolumn{2}{c}{CON-4} & \multicolumn{2}{c}{ARC-2} & \multicolumn{2}{c}{ARC-7} \\
\cmidrule(lr){2-3}\cmidrule(lr){4-5}\cmidrule(lr){6-7}\cmidrule(lr){8-9}\cmidrule(lr){10-11}\cmidrule(lr){12-13}
 & RTE & ATE & RTE & ATE & RTE & ATE & RTE & ATE & RTE & ATE & RTE & ATE \\
\midrule
ANYmal~\cite{ANYmal}
 & \GTsecond{1.9} & \GTfirst{18.9} & 3.1 & 98.7 & \GTsecond{3.5} & 73.6 & 4.8 & \GTsecond{137.6} & \GTfirst{2.2} & \GTsecond{29.5} & \textbf{\GTfirst{1.5}} & \GTsecond{17.5} \\
InEKF~\cite{inekf}
 & 2.3 & 53.2 & \underline{\GTfirst{1.7}} & \GTsecond{66.2} & 3.7 & \GTsecond{57.7} & \underline{\GTfirst{2.3}} & 492.9 & 3.4 & 44.1 & 3.1 & 32.9 \\
CAPO~\cite{CAPO}
 & 45.6 & 1458.8 & 17.7 & 1197.0 & 34.0 & 1911.0 & 97.4 & 2651.4 & 76.6 & 718.8 & 71.1 & 581.6 \\
MUSE~\cite{MUSE}
 & 3.7 & 87.1 & 3.8 & 126.4 & 9.9 & 448.0 & 8.8 & 261.0 & 8.9 & 77.2 & 10.7 & 65.0 \\
AirIO$^{\dagger}$~\cite{airio}
 & 6.8 & 95.1 & 4.9 & 107.3 & 7.7 & 211.8 & 11.1 & 215.9 & 13.8 & 76.3 & 16.1 & 56.1 \\
TLIO~\cite{Tlio}
 & 5.3 & 90.4 & 4.5 & 140.1 & 11.7 & 198.6 & 9.1 & 266.4 & 16.3 & 81.7 & 3.1 & \GTfirst{16.8} \\
SSIO~\cite{ssio}
 & 11.9 & 357.5 & 6.8 & 466.3 & 10.9 & 269.4 & 14.4 & 1403.0 & 32.9 & 218.5 & 13.2 & 179.8 \\
Cerberus 2.0~\cite{Cerberus2}
 & 10.9 & 512.1 & 4.6 & 446.9 & 7.5 & 889.8 & 28.6 & 2801.4 & 19.9 & 200.7 & 7.8 & 310.2 \\
 Contact~\cite{Contact}
 & 204.8 & 4758.1 & 43.4 & 2793.4 & - & - & - & - & - & - & 230.0 & 3091.9 \\
DCE~\cite{DCE}
 & 29.8 & 1032.7 & 19.4 & 1026.7 & 54.5 & 1040.6 & 51.4 & 3388.9 & 41.7 & 311.1 & 67.4 & 339.8 \\
\rowcolor{GTShade}
\textbf{Ours}
 & \GTfirst{1.8} & \GTsecond{25.9} & \GTsecond{2.2} & \GTfirst{57.9} & \GTfirst{3.1} & \GTfirst{52.1} & \GTsecond{2.6} & \GTfirst{114.8} & \GTsecond{3.2} & \GTfirst{11.6} & \underline{\GTsecond{1.6}} & 26.5 \\
\midrule
ROVIO~\cite{ROVIO}
 & 7.9 & 162.8 & 8.5 & 324.8 & 7.5 & 137.7 & 26.0 & 754.3 & 6.6 & 44.0 & - & - \\
R-VIO2~\cite{R-VIO2}
 & - & - & 4.3 & 36.1 & 271.0 & 1752.9 & 132.1 & 2224.6 & 20.0 & 44.9 & 221.4 & 827.5 \\
OpenVINS~\cite{OpenVINS}
 & 6.3 & 42.1 & 2.5 & 35.8 & 2.4 & 38.8 & 38.8 & 412.0 & \underline{2.0} & 10.2 & - & - \\
DynaVINS~\cite{DynaVINS}
 & 5.8 & 101.2 & 6.1 & 146.6 & 5.0 & 154.2 & 19.4 & 332.3 & 3.1 & 19.0 & 5.8 & 45.0 \\
DBA-Fusion~\cite{DBA-Fusion}
 & - & - & 6.2 & 28.2 & 8.0 & 50.0 & 7.1 & 80.5 & - & - & - & - \\
VINS-Fusion~\cite{VINS-Fusion}
 & 4.0 & 50.6 & 2.7 & 39.9 & 2.5 & \underline{31.6} & 16.0 & 142.3 & 2.6 & 22.2 & 3.9 & 32.1 \\
\midrule
DPVO~\cite{DPVO}
 & 3.4 & 42.6 & 7.7 & 138.3 & 79.6 & 1217.8 & 91.8 & 1175.4 & 58.5 & 181.6 & 755.5 & 454.4 \\
DROID-SLAM~\cite{DROID-SLAM}
 & 83.3 & 1026.3 & 73.4 & 641.5 & 100.8 & 1394.7 & 149.7 & 1531.2 & 36.4 & 146.0 & 126.2 & 522.5 \\
\midrule
DPVO + InEKF
 & 2.0 & 27.0 & 2.0 & 42.1 & 3.4 & 63.4 & 4.1 & 85.4 & 2.5 & \underline{9.6} & 4.3 & 24.1 \\
DPVO + ROS2-InEKF
 & 2.1 & 50.5 & 3.1 & 98.0 & 3.3 & 65.5 & 4.2 & 126.8 & 2.3 & 13.5 & 5.1 & 29.1 \\
DPVO + AirIO$^{\dagger}$
 & 5.8 & 90.6 & 4.8 & 88.9 & 5.9 & 163.0 & 12.5 & 165.7 & 10.1 & 37.6 & 18.6 & 46.5 \\
DPVO + TLIO
 & 3.8 & 55.0 & 3.9 & 110.5 & 6.4 & 101.6 & 8.5 & 130.9 & 4.7 & 20.1 & 3.9 & 45.4 \\
DPVO + SSIO
 & 5.4 & 105.7 & 3.7 & 122.8 & 5.3 & 150.8 & 12.1 & 138.4 & 11.4 & 54.1 & 14.5 & 131.5 \\
DPVO + Contact
 & 30.7 & 482.9 & 20.6 & 311.2 & 112.8 & 1099.8 & 56.4 & 900.9 & 42.7 & 136.2 & 71.3 & 184.2 \\
DPVO + DCE
 & 65.9 & 957.3 & - & - & 491.0 & 2443.7 & 46.4 & 901.3 & 648.7 & 1112.9 & 117.6 & 271.5 \\
DROID + AirIO$^{\dagger}$
 & 6.2 & 83.3 & 6.9 & 77.3 & 10.7 & 167.9 & 11.4 & 153.2 & 13.1 & 43.9 & 14.7 & 32.5 \\
DROID + TLIO
 & 5.8 & 100.0 & 4.7 & 57.7 & 8.0 & 131.4 & 7.0 & \underline{78.7} & 361.0 & 503.8 & 2.7 & 8.9 \\
DROID + SSIO
 & 11.5 & 311.2 & 8.4 & 435.4 & 10.8 & 224.9 & 15.7 & 1333.5 & 26.8 & 209.8 & 15.0 & 156.5 \\
DROID + Contact
 & 26.4 & 756.0 & 21.5 & 912.0 & 42.7 & 684.2 & 50.6 & 2831.3 & 53.7 & 173.7 & 69.8 & 271.2 \\
DROID + DCE
 & 236.0 & 1572.4 & 72.1 & 2240.4 & 805.7 & 2335.0 & 161.3 & 3777.3 & 618.8 & 3481.7 & 260.5 & 1821.4 \\
 DROID + InEKF
 & 2.1 & 21.3 & 3.7 & \underline{17.8} & 4.1 & 65.5 & 2.9 & 346.3 & 301.6 & 520.7 & 14.9 & 38.7 \\
DROID + ROS2-InEKF
 & 2.3 & 27.8 & 10.0 & 88.4 & 5.4 & 82.0 & 3.9 & 354.4 & 47.3 & 184.7 & 4.3 & \underline{7.6} \\
\rowcolor{GTShade}
\textbf{DPVO + Ours}
 & \textbf{1.5} & \underline{10.9} & 1.9 & 47.1 & \underline{1.9} & \textbf{29.4} & \textbf{2.1} & 85.3 & \textbf{1.6} & \textbf{6.1} & 2.6 & 29.1 \\
 \rowcolor{GTShade}
\textbf{DROID + Ours}
 & \underline{1.7} & \textbf{7.0} & 2.1 & \textbf{13.7} & \underline{1.9} & 39.8 & \underline{2.3} & \textbf{26.0} & 13.7 & 25.3 & \textbf{1.5} & \textbf{2.9} \\
\midrule
Cerberus (Stereo)~\cite{Cerberus}
 & 2.3 & 108.3 & \textbf{1.6} & 36.8 & \textbf{1.8} & 119.3 & 5.2 & 401.7 & 16.3 & 141.6 & 25.9 & 170.8 \\
\bottomrule
\end{tabular}%
}
\endgroup
\end{table*}

\section{Qualitative Analysis}\label{qualitative analysis}

\begin{figure*}
    \centering
    \includegraphics[width=\linewidth]{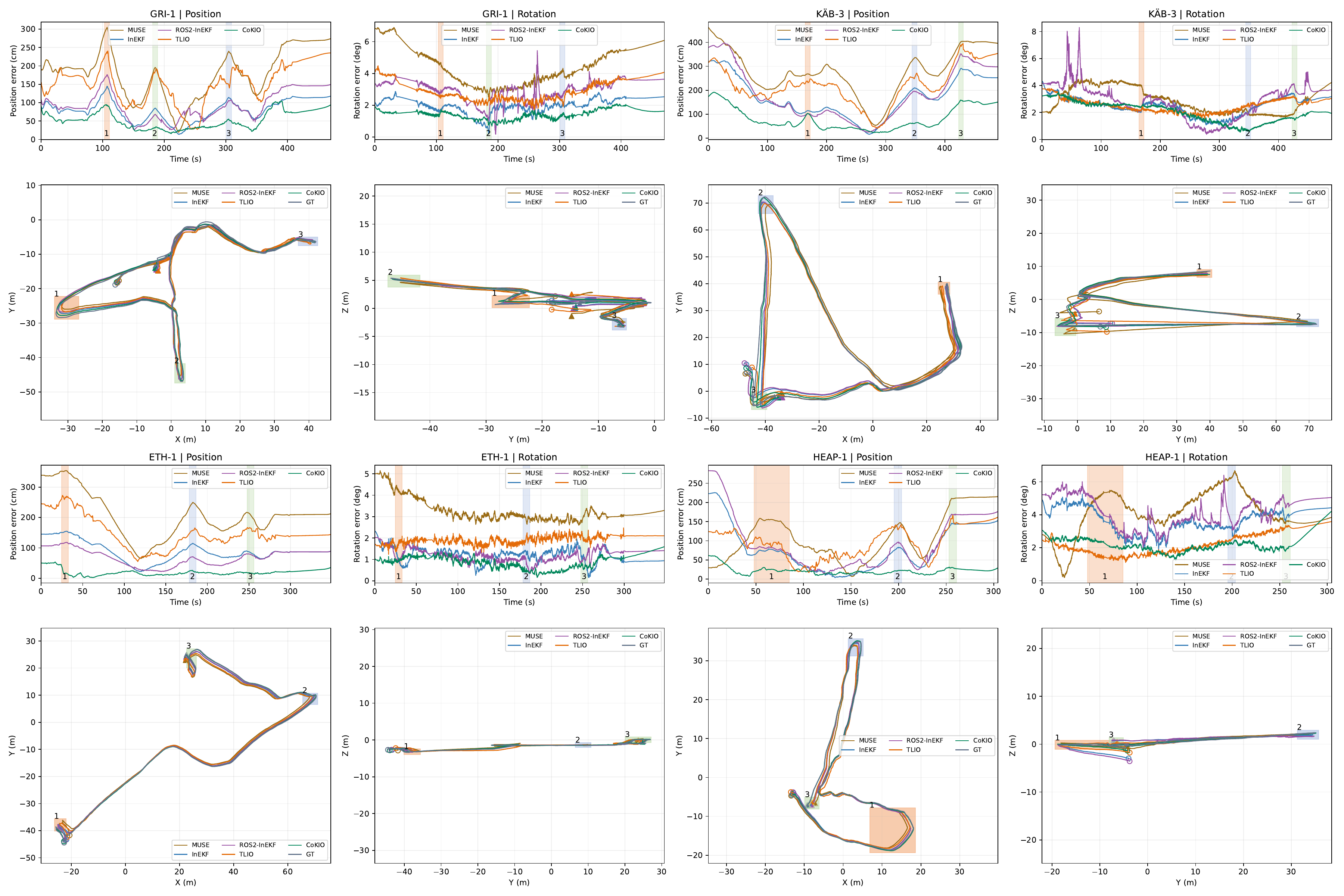}
    \caption{Comparison of CoKIO with MUSE~\cite{MUSE}, InEKF~\cite{inekf}, ROS2-InEKF~\cite{inekf}, and TLIO~\cite{Tlio} on GRI-1, K\"AB-3, ETH-1, and HEAP-1. Each sequence shows position and orientation errors over time alongside trajectory projections onto the XY and YZ planes. Shaded intervals and trajectory boxes with matching colors and indices indicate the same turning segments, linking temporal error variations to local trajectory deviations. GT denotes the ground-truth trajectory. }
    \label{fig:placeholder}
\end{figure*}

The figure compares CoKIO with MUSE~\cite{MUSE}, InEKF~\cite{inekf}, ROS2-InEKF~\cite{inekf}, and TLIO~\cite{Tlio} on GRI-1, K\"AB-3, ETH-1, and HEAP-1. For each sequence, we plot position and orientation errors over time alongside trajectory projections onto the XY and YZ planes. Shaded time intervals and trajectory boxes with matching colors and indices identify the same turning maneuvers, linking the temporal error patterns to their spatial locations.

During turning, orientation errors can redirect subsequent translations expressed in the body frame, amplifying position errors. Tracking the changing direction of motion is therefore important for maintaining accurate trajectories through rapid turns. CoKIO combines a structured motion baseline that accounts for changes in the direction of travel with a learned residual that adapts this baseline to the robot's actual execution. This design is intended to constrain the accumulation of motion errors as the robot changes heading.

The highlighted intervals illustrate this behavior. Several competing methods exhibit pronounced position-error peaks around the marked turns, whereas CoKIO generally maintains lower position errors with smaller fluctuations. This is particularly evident at the second marked turn in K\"AB-3 and the later turns in ETH-1 and HEAP-1. The matching trajectory boxes locate these error excursions at the corresponding turning maneuvers, while the orientation-error curves show comparatively stable estimates for CoKIO through most of these intervals. These observations are consistent with the benefit of combining a structured motion baseline with execution-conditioned corrections, although the qualitative comparison alone does not isolate their individual contributions.

\section{Videos for the GrandTour Dataset}~\label{Videos}
We provide supplementary videos for the six trajectories in our evaluation split and the six official GrandTour test trajectories~\cite{GrandTour}. For our evaluation split, the videos synchronize camera recordings with estimated trajectories and position and orientation error curves over time.

\textbf{Our evaluation split.}
We present two groups of comparisons. The first compares standalone CoKIO with MUSE~\cite{MUSE}, InEKF~\cite{inekf}, ROS2-InEKF~\cite{inekf}, and TLIO~\cite{Tlio}. The second compares DPVO+CoKIO with native DPVO~\cite{DPVO}, DPVO+InEKF, DPVO+TLIO, stereo Cerberus~\cite{Cerberus}, and VINS-Fusion~\cite{VINS-Fusion}. The synchronized trajectory views and error curves complement the quantitative results by revealing when errors accumulate and how individual methods respond to challenging segments. Cerberus is omitted from the ARC-1 visualization because its large drift would otherwise obscure the remaining trajectories.

\textbf{Official benchmark.}
We additionally present DPVO~\cite{DPVO}, CoKIO, and DPVO+CoKIO on the official benchmark. Together with the results on our evaluation split, these videos demonstrate strong performance of CoKIO and its visual fusion across both evaluation protocols. ARC-7 provides a particularly challenging example, with extremely poor illumination and smoke. After traversing a nearly dark segment, native DPVO stops producing pose estimates, whereas CoKIO and DPVO+CoKIO continue estimating the robot's state throughout the trajectory. This example highlights the value of the proprioceptive motion prior for maintaining state estimation when visual observations become unreliable.

{
    \small
    \bibliographystyle{ieeenat_fullname}
    \bibliography{main}
}


%% file: sec/0_abstract.tex
\begin{abstract}
Reliable odometry for quadruped robots remains challenging under unreliable contact and degraded visual observations. Motion commands provide useful priors, while the actual motion of the robot would differ from its intended motion. The key challenge is to exploit these priors while accounting for execution-dependent deviations through proprioceptive feedback. We propose CoKIO, a command-conditioned kinematic-inertial odometry (KIO) framework that explicitly combines nominal motion with learned residual corrections. Command integration supplies a metric translation prior, while gyroscope integration provides a rotation prior. A recurrent network conditions its corrections on joint observations and recent motion history, recursively composing full 6-DoF trajectories. Beyond standalone odometry, CoKIO formulates its relative translation and rotation estimates as motion factors in visual bundle adjustment. These factors anchor monocular metric scale and provide complementary constraints for reducing drift in visual odometry (VO) and visual-inertial odometry (VIO). Experiments on GrandTour and Go2 demonstrate state-of-the-art KIO performance and integrating CoKIO with VO and VIO backends further yields substantial improvements in trajectory accuracy. Code will be released.
\end{abstract}

%% file: sec/1_intro.tex
\section{Introduction}
\label{sec:intro}

Accurate odometry is essential for autonomous legged robots, providing motion estimates for navigation and control. Kinematic-inertial odometry (KIO)~\cite{inekf, MUSE, Cerberus, Cerberus2, CAPO, DRIFT, TRACE} has been widely investigated for its ability to estimate robot motion by integrating proprioceptive and inertial measurements, independent of visual observations. In parallel, visual odometry (VO)~\cite{ORB-SLAM2, DPVO, DROID-SLAM, pi3mos, SCE-SLAM, cuVSLAM} and visual-inertial odometry (VIO)~\cite{OpenVINS, VINS-Mono, VINS-Fusion, DBA-Fusion} have also attracted extensive attention and widespread adoption by exploiting rich environmental observations to constrain motion. Nevertheless, reliable odometry remains challenging as legged robots traverse uneven terrain, experience foot slip, and encounter degraded visual conditions.

Existing KIO methods for legged robots employ diverse proprioceptive fusion strategies for motion estimation. Contact-based estimators, including InEKF~\cite{inekf}, DRIFT~\cite{DRIFT}, and CAPO~\cite{CAPO}, use foot-ground contact constraints to correct inertial drift. However, foot slip and contact transitions could compromise these constraints and introduce estimation errors. MUSE~\cite{MUSE} and the Cerberus series~\cite{Cerberus, Cerberus2} mitigate these errors through explicit slip detection or additional stereo vision and inertial measurements, but their effectiveness depends on the detection reliability and measurement quality. As shown in Fig.~\ref{fig:teaser} (a), the mean absolute trajectory error (ATE) values of the evaluated KIO methods~\cite{inekf, MUSE, Cerberus2, CAPO} and the built-in state estimator of ANYmal in the GrandTour dataset~\cite{GrandTour} highlight persistent challenges in stable control of trajectory drift across various quadrupedal locomotion conditions. In contrast, learning-based approaches~\cite{Legolas, TRACE} reduce reliance on explicit models. Legolas~\cite{Legolas} uses motion commands and proprioceptive observations as input features, leaving their complementary roles as motion priors and execution feedback largely implicit. However, we believe that these signals can be exploited more effectively by explicitly constructing nominal motion from commands and gyroscope integration, while using observations and motion history jointly to learn execution-dependent corrections.

In this paper, we propose CoKIO, a command-conditioned kinematic-inertial odometry framework, which more effectively utilizes the complementarity of motion commands and proprioceptive observations. Explicitly constructing a nominal motion estimate from commands and integrated gyroscope measurements, while learning execution-dependent corrections from joint observations and recent motion history, CoKIO predicts an accurate full 6-DoF trajectory. As shown in Fig.~\ref{fig:teaser} (a), CoKIO achieves lower mean absolute trajectory error than the evaluated KIO baselines on GrandTour dataset while keeping stable. Moreover, CoKIO provides metric relative-motion constraints for visual estimation beyond standalone odometry. Although recent monocular VO methods~\cite{SCE-SLAM, D3VO} incorporate learned scale priors or enforce scale consistency, monocular reprojection geometry alone cannot determine absolute metric scale, and the accuracy of the recovered scale depends on the supplied priors. VIO~\cite{OpenVINS, VINS-Mono, DBA-Fusion, FoundationVIO} recovers metric scale through inertial information but remains sensitive to inertial errors, insufficient motion excitation, and degraded visual observations. As shown in Fig.~\ref{fig:teaser} (b), incorporating relative translation and rotation estimates from CoKIO into visual bundle adjustment yields pronounced accuracy gains across all six evaluated VO and VIO backends, reducing mean absolute trajectory error by 44.2\%-97.7\% relative to their native estimates. 

Our main contributions are summarized as follows:
\begin{itemize}
    \item We propose CoKIO, a command-conditioned kinematic-inertial odometry framework that integrates command-derived translation and gyro-integrated rotation priors with execution-dependent residual corrections for 6-DoF motion estimation from proprioceptive information.
    \item We formulate the relative translation and rotation estimates from CoKIO as motion factors in visual bundle adjustment, providing metric constraints that anchor monocular scale and reduce trajectory drift while retaining the native VO and VIO backend formulations.
    \item Extensive experiments on the GrandTour and Go2 datasets demonstrate that the proposed CoKIO achieves state-of-the-art performance, together with consistent improvements across six VO and VIO backends.
\end{itemize}

%% file: sec/2_related.tex
\begin{figure*}
    \centering
    \includegraphics[width=\linewidth]{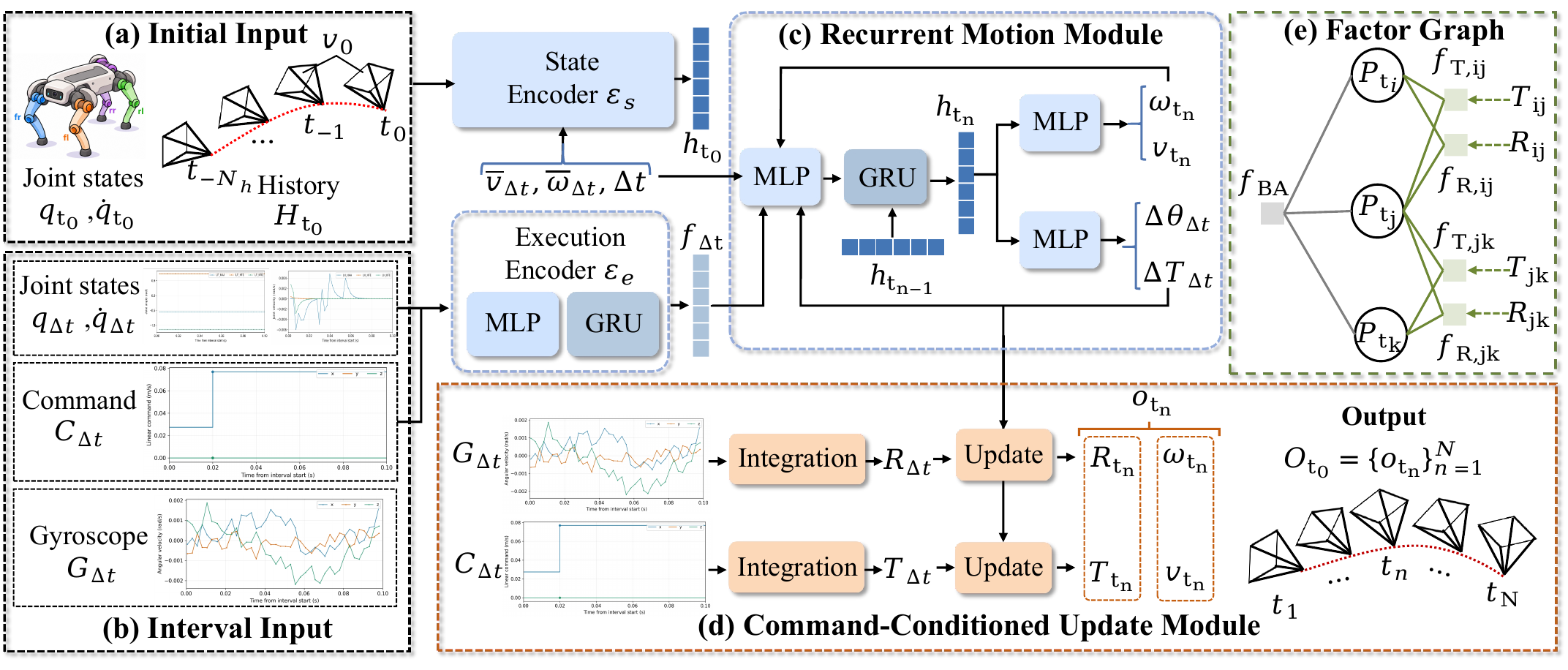}
    \caption{Overview of CoKIO. For a window anchored at $t_0$, (a) historical poses $H_{t_0}$, initial velocity $v_0$, and joint states $(q_{t_0},\dot{q}_{t_0})$ describe the robot's initial motion context. Together with the first-interval motion inputs $\{\bar{v}_{\Delta t},\bar{\omega}_{\Delta t},\varDelta t\}$, they are encoded by the state encoder $\varepsilon_s(\cdot)$ to initialize the recurrent hidden state $h_{t_0}$. (b) Joint and command sequences $q_{\Delta t},\dot{q}_{\Delta t},C_{\Delta t}$ within each interval $(t_{n-1},t_n]$ are summarized by the execution encoder $\varepsilon_e(\cdot)$ into an execution feature $f_{\Delta t}$, while gyroscope measurements $G_{\Delta t}$ follow a separate integration branch. (c) The recurrent motion module combines $f_{\Delta t}$, interval motion inputs $\{\bar{v}_{\Delta t},\bar{\omega}_{\Delta t},\varDelta t\}$ and previous predictions with the hidden state $h_{t_{n-1}}$ to estimate rotation and translation corrections $(\Delta \theta_{\Delta t},\Delta T_{\Delta t})$ and endpoint velocities $(v_{t_n},\omega_{t_n})$. These predictions are fed back to the next recurrent step. (d) The update module combines the corrections with command-integrated translation $T_{\Delta t}$ and gyro-integrated rotation $R_{\Delta t}$ to obtain the corrected pose $R_{t_n}, T_{t_n}$ in $t_n$. Together with the predicted velocities, it forms the output state $o_{t_n}$. Repeating this process yields the state sequence $O_{t_0}=\{o_{t_n}\}_{n=1}^{N}$. (e) Relative translation $T_{ij}$ and rotation $R_{ij}$ derived from the estimated trajectory provide additional motion constraints $f_{T,ij}$ and $f_{R,ij}$ for frame $i$ and $j$ in bundle adjustment for VO and VIO methods.}

    \label{fig:pipeline}
\end{figure*}

\section{Related Work}
\label{sec:related-work}
\subsection{Kinematic-Inertial Odometry}
Kinematic-inertial odometry (KIO) estimates legged robot motion from joint kinematics and inertial measurements. Although contact-aided InEKF~\cite{inekf} and DRIFT~\cite{DRIFT} exploit contact constraints to correct inertial propagation, their precision depends on contact reliability and kinematic modeling. Learned contact estimation~\cite{DCE} improves contact detection, while multi-IMU proprioceptive odometry~\cite{MIPO} uses extra leg inertial measurements to reduce errors from nonideal foot contact. Recent systems such as MUSE~\cite{MUSE} advance multi-sensor estimation for quadrupeds. In contrast, learning-based methods model motion from proprioceptive histories. For example, Legolas~\cite{Legolas} learns leg-inertial odometry in simulation and transfers it to real quadrupeds. TRACE~\cite{TRACE} predicts relative displacement, rotation, and body velocity from inertial and joint histories under unreliable contact. Command-conditioned prediction has also been explored by AutoOdom~\cite{AutoOdom}, which targets 2D horizontal displacement for humanoid odometry. CoKIO targets full 6-DoF motion, learning execution-dependent corrections to command-integrated translation and gyro-integrated rotation, and provides these estimates as metric constraints for visual optimization.

\subsection{Visual Odometry}
Visual odometry and SLAM recover camera motion from image correspondences. Geometric systems like ORB-SLAM2~\cite{ORB-SLAM2}, learned optimization systems such as DROID-SLAM~\cite{DROID-SLAM} and DPVO~\cite{DPVO} jointly estimate camera poses and scene geometry. However, image reprojection alone cannot determine absolute metric scale in monocular settings. While D3VO~\cite{D3VO} learns metric-depth priors from stereo-video training and incorporates it into monocular direct VO, learned metric-depth models such as Depth Pro~\cite{DepthPro} provide another scale source via training-derived priors rather than direct distance measurement. Such predictions can inform metric reconstruction, but their scale accuracy remains an estimation problem rather than a geometric guarantee. Recent SCE-SLAM~\cite{SCE-SLAM} propagates scene-coordinate embeddings and constrains bundle adjustment to a reference scale to reduce drift. However, scale consistency differs from metric accuracy. In contrast, our CoKIO supplies robot-motion-based metric translation and rotation constraints, complementing visual geometry without inferring scale from scene appearance.

\subsection{Visual-Inertial Odometry}
Visual-inertial odometry combines images and IMU measurements to estimate motion. Accelerometer readings render metric scale observable under sufficiently rich motion, yet noise and bias can severely degrade translational accuracy. Traditional methods include filtering-based estimators like OpenVINS~\cite{OpenVINS} and optimization-based systems such as VINS-Mono~\cite{VINS-Mono} and Basalt~\cite{basalt}. The latter jointly refine poses, scene geometry, and inertial states inside a sliding window, using iterative relinearization to boost accuracy at higher computational cost. End-to-end learned methods, including VINet~\cite{VINet} and selective sensor fusion~\cite{SelectiveFusion}, learn visual-inertial representations to regress motion directly. However, their performance is vulnerable to deployment shifts and severe sensor degradation. Hybrid approaches merge learned components with geometric optimization. For example, DBA-Fusion~\cite{DBA-Fusion} integrates deep dense BA with inertial and other sensor factors, while FoundationVIO~\cite{FoundationVIO} fuses feed-forward geometry with inertial factors to recover metric scale. Despite retaining explicit geometric constraints, these methods remain sensitive to errors in visual predictions and inertial measurements, and reliable scale initialization still demands informative motion.

%% file: sec/3_method.tex
\section{Method}\label{sec:method}
\subsection{Command-Conditioned KIO}
\subtitle{Overall.}
Our key idea is that motion commands provide a prior prediction of future robot motion, which can be refined using observations of its actual execution. Since the robot may not follow commands exactly, CoKIO uses joint and inertial measurements to learn corrections to the commanded motion, providing a motion prior informed by actual execution for kinematic-inertial odometry. 

As illustrated in Fig.~\ref{fig:pipeline}, for a window anchored at $t_0$, the state encoder $\varepsilon_s(\cdot)$ receives historical poses $H_{t_0}$, the initial velocity state $v_0$, and joint positions and velocities $(q_{t_0},\dot{q}_{t_0})$. Together with the first interval's equivalent commanded linear velocity $\bar{v}_{\Delta t}$, gyro-derived angular velocity $\bar{\omega}_{\Delta t}$ and $\varDelta t$, these inputs initialize the recurrent hidden state $h_{t_0}$. Within each interval $\varDelta t$, the execution encoder $\varepsilon_e(\cdot)$ summarizes joint measurements $(q_{\Delta t},\dot{q}_{\Delta t})$ and motion commands $C_{\Delta t}$ into an execution feature $f_{\Delta t}$. The recurrent motion module combines $f_{\Delta t}$, the interval motion input, and previous predictions with the hidden state $h_{t_{n-1}}$ to estimate rotation and translation corrections $(\Delta \theta_{\Delta t},\Delta T_{\Delta t})$ and endpoint linear and angular velocities $(v_{t_n},\omega_{t_n})$. These predictions are fed back to the next recurrent step. The update module composes the corrections with command-integrated translation $T_{\Delta t}$ and gyro-integrated rotation $R_{\Delta t}$ to obtain the corrected translation $T_{t_n}$ and orientation $R_{t_n}$, both expressed relative to the body frame at $t_0$. Together with the endpoint velocities, expressed in the body frame at $t_n$, they form the output state $o_{t_n}=(T_{t_n},R_{t_n},v_{t_n},\omega_{t_n})$. Repeating this process yields the sequence $O_{t_0}=\{o_{t_n}\}_{n=1}^{N}$, with each estimate using observations received through its endpoint.

\begin{table*}[!t]
\centering
\caption{
Performance comparison on the GrandTour dataset~\cite{GrandTour}. The four row groups, from top to bottom, are standalone KIO, VIO, VO, and fusion methods. Each trajectory reports ATE (cm) / ARE ($^\circ$) and RPE$_{1s}$ (cm) / RRE$_{1s}$ ($^\circ$) in two columns. Lower is better. Within standalone KIO, the best and second-best values are \GTfirst{red} and \GTsecond{blue}, respectively. Across all methods, they are \textbf{bold} and \underline{underlined}, respectively. Rankings use the displayed precision, with equal displayed values sharing the same rank.
}
\label{tab:grandtour_six_across}
\begingroup
\fontsize{8}{9.6}\selectfont
\setlength{\tabcolsep}{2pt}
\renewcommand{\arraystretch}{1.12}
\resizebox{\textwidth}{!}{%
\begin{tabular}{@{}l*{6}{c@{\hspace{3pt}}c}@{}}
\toprule
 & \multicolumn{2}{c}{GRI-1} & \multicolumn{2}{c}{ETH-1} & \multicolumn{2}{c}{ARC-1} & \multicolumn{2}{c}{SNOW-1} & \multicolumn{2}{c}{K\"{A}B-3} & \multicolumn{2}{c}{HEAP-1} \\
\cmidrule(lr){2-3}\cmidrule(lr){4-5}\cmidrule(lr){6-7}\cmidrule(lr){8-9}\cmidrule(lr){10-11}\cmidrule(lr){12-13}
Methods & \GTheadA & \GTheadR & \GTheadA & \GTheadR & \GTheadA & \GTheadR & \GTheadA & \GTheadR & \GTheadA & \GTheadR & \GTheadA & \GTheadR \\
\midrule
ANYmal~\cite{ANYmal} & \GTpair{\GTsecond{63.0}}{2.83} & \GTpair{\GTsecond{3.2}}{0.19} & \GTpair{\GTsecond{36.0}}{\textbf{\GTfirst{0.75}}} & \GTpair{\GTsecond{2.3}}{0.20} & \GTpair{76.1}{2.87} & \GTpair{5.9}{0.27} & \GTpair{62.1}{3.64} & \GTpair{\GTsecond{9.6}}{0.53} & \GTpair{430.7}{6.51} & \GTpair{\GTsecond{3.3}}{0.19} & \GTpair{\GTsecond{88.8}}{\GTsecond{3.68}} & \GTpair{2.8}{0.21} \\
MUSE~\cite{MUSE} & \GTpair{191.8}{4.69} & \GTpair{4.5}{\underline{\GTsecond{0.15}}} & \GTpair{218.0}{3.32} & \GTpair{4.0}{\underline{\GTsecond{0.15}}} & \GTpair{215.3}{7.04} & \GTpair{3.6}{\underline{\GTsecond{0.17}}} & \GTpair{110.6}{\textbf{\GTfirst{2.93}}} & \GTpair{10.1}{\underline{\GTsecond{0.52}}} & \GTpair{293.2}{3.05} & \GTpair{4.8}{\underline{\GTsecond{0.13}}} & \GTpair{125.1}{4.31} & \GTpair{3.6}{\GTsecond{0.18}} \\
InEKF~\cite{inekf} & \GTpair{99.6}{\GTsecond{2.58}} & \GTpair{3.4}{0.23} & \GTpair{64.1}{1.83} & \GTpair{2.7}{0.22} & \GTpair{82.2}{3.25} & \GTpair{\GTfirst{2.5}}{0.29} & \GTpair{\GTsecond{55.6}}{\GTsecond{3.58}} & \GTpair{\textbf{\GTfirst{9.4}}}{0.54} & \GTpair{\GTsecond{178.8}}{\GTsecond{3.00}} & \GTpair{3.5}{0.22} & \GTpair{95.4}{3.84} & \GTpair{\GTsecond{2.6}}{0.32} \\
ROS2-InEKF~\cite{inekf} & \GTpair{100.0}{3.05} & \GTpair{3.9}{0.39} & \GTpair{73.5}{1.26} & \GTpair{\GTfirst{2.2}}{0.20} & \GTpair{\GTsecond{66.0}}{\GTsecond{1.65}} & \GTpair{\GTfirst{2.5}}{0.31} & \GTpair{74.8}{7.26} & \GTpair{9.7}{0.53} & \GTpair{213.1}{3.11} & \GTpair{4.4}{0.47} & \GTpair{117.3}{4.29} & \GTpair{3.7}{0.42} \\
Cerberus2.0~\cite{Cerberus2} & \GTpair{1040.7}{30.69} & \GTpair{9.1}{4.37} & \GTpair{228.7}{10.72} & \GTpair{11.2}{5.41} & \GTpair{479.7}{27.28} & \GTpair{10.1}{5.29} & \GTpair{92.1}{10.20} & \GTpair{10.8}{2.56} & \GTpair{473.4}{11.56} & \GTpair{7.7}{3.92} & \GTpair{178.7}{9.61} & \GTpair{12.7}{6.15} \\
CAPO~\cite{CAPO} & \GTpair{2316.9}{131.81} & \GTpair{71.8}{18.15} & \GTpair{3202.8}{104.88} & \GTpair{254.2}{12.31} & \GTpair{1669.2}{142.09} & \GTpair{68.5}{19.05} & \GTpair{443.9}{125.85} & \GTpair{39.2}{15.60} & \GTpair{4604.0}{137.48} & \GTpair{104.4}{11.97} & \GTpair{1332.2}{150.85} & \GTpair{68.4}{15.64} \\
\rowcolor{GTShade}
\textbf{Ours} & \GTpair{\GTfirst{57.3}}{\GTfirst{1.47}} & \GTpair{\GTfirst{3.1}}{\textbf{\GTfirst{0.13}}} & \GTpair{\GTfirst{21.6}}{\GTsecond{0.95}} & \GTpair{\GTsecond{2.3}}{\textbf{\GTfirst{0.14}}} & \GTpair{\GTfirst{57.9}}{\GTfirst{1.52}} & \GTpair{\GTsecond{2.7}}{\textbf{\GTfirst{0.14}}} & \GTpair{\GTfirst{48.5}}{4.61} & \GTpair{9.7}{\textbf{\GTfirst{0.51}}} & \GTpair{\GTfirst{93.8}}{\GTfirst{2.15}} & \GTpair{\GTfirst{2.1}}{\textbf{\GTfirst{0.11}}} & \GTpair{\GTfirst{23.7}}{\GTfirst{2.30}} & \GTpair{\GTfirst{2.1}}{\textbf{\GTfirst{0.13}}} \\

\midrule
R-VIO2~\cite{R-VIO2} & \GTpair{248.3}{2.46} & \GTpair{42.6}{0.29} & \GTpair{--}{--} & \GTpair{--}{--} & \GTpair{51.2}{\underline{0.90}} & \GTpair{6.7}{0.21} & \GTpair{12468.9}{152.59} & \GTpair{4013.5}{15.15} & \GTpair{275.1}{2.10} & \GTpair{31.1}{0.20} & \GTpair{46.1}{\underline{0.65}} & \GTpair{16.5}{\textbf{0.13}} \\
ROVIO~\cite{ROVIO} & \GTpair{--}{--} & \GTpair{--}{--} & \GTpair{26739.1}{22.08} & \GTpair{939.3}{0.65} & \GTpair{499.0}{3.57} & \GTpair{14.1}{0.24} & \GTpair{577.6}{57.22} & \GTpair{42.1}{0.55} & \GTpair{--}{--} & \GTpair{--}{--} & \GTpair{353.4}{4.72} & \GTpair{27.8}{0.25} \\
OpenVINS~\cite{OpenVINS} & \GTpair{45.8}{1.05} & \GTpair{3.6}{0.25} & \GTpair{33.1}{\underline{0.76}} & \GTpair{3.4}{0.32} & \GTpair{53.6}{1.23} & \GTpair{2.7}{0.20} & \GTpair{204.6}{12.50} & \GTpair{77.1}{0.55} & \GTpair{48.4}{\textbf{0.92}} & \GTpair{2.7}{0.21} & \GTpair{22.9}{\textbf{0.50}} & \GTpair{1.8}{0.15} \\
VINS-Fusion~\cite{VINS-Fusion} & \GTpair{89.4}{1.98} & \GTpair{3.5}{0.40} & \GTpair{73.2}{0.95} & \GTpair{2.4}{0.52} & \GTpair{33.4}{1.13} & \GTpair{3.6}{0.56} & \GTpair{52.6}{8.80} & \GTpair{17.1}{0.59} & \GTpair{70.7}{1.11} & \GTpair{2.7}{0.45} & \GTpair{76.3}{0.76} & \GTpair{3.1}{0.42} \\
DynaVINS~\cite{DynaVINS} & \GTpair{138.7}{1.42} & \GTpair{4.2}{0.40} & \GTpair{43.7}{0.86} & \GTpair{2.1}{0.48} & \GTpair{63.3}{1.47} & \GTpair{2.4}{0.58} & \GTpair{5547.6}{87.91} & \GTpair{2681.5}{9.62} & \GTpair{136.3}{1.74} & \GTpair{3.0}{0.44} & \GTpair{172.7}{1.41} & \GTpair{6.7}{0.44} \\
DBA-Fusion~\cite{DBA-Fusion} & \GTpair{--}{--} & \GTpair{--}{--} & \GTpair{167.6}{0.95} & \GTpair{20.5}{0.33} & \GTpair{42.0}{1.67} & \GTpair{5.9}{0.35} & \GTpair{55.8}{5.40} & \GTpair{16.8}{0.62} & \GTpair{59.4}{\underline{0.99}} & \GTpair{9.4}{0.19} & \GTpair{--}{--} & \GTpair{--}{--} \\
BotVIO~\cite{BotVIO} & \GTpair{2048.6}{107.24} & \GTpair{39.8}{3.85} & \GTpair{1926.5}{57.95} & \GTpair{37.8}{2.99} & \GTpair{1625.1}{142.38} & \GTpair{34.1}{3.89} & \GTpair{264.8}{39.85} & \GTpair{20.2}{2.14} & \GTpair{2251.6}{45.28} & \GTpair{44.8}{1.92} & \GTpair{977.0}{48.24} & \GTpair{31.7}{2.49} \\
\midrule
DROID-SLAM~\cite{DROID-SLAM} & \GTpair{300.5}{4.47} & \GTpair{8.5}{0.25} & \GTpair{382.9}{2.75} & \GTpair{10.0}{0.31} & \GTpair{1743.1}{62.34} & \GTpair{53.5}{3.49} & \GTpair{\underline{45.4}}{5.07} & \GTpair{9.6}{0.53} & \GTpair{3405.4}{137.53} & \GTpair{204.4}{8.31} & \GTpair{327.9}{3.23} & \GTpair{9.2}{0.17} \\
cuVSLAM-Mono~\cite{cuVSLAM} & \GTpair{958.2}{6.95} & \GTpair{49.2}{0.46} & \GTpair{724.3}{7.48} & \GTpair{53.5}{0.36} & \GTpair{1706.9}{98.61} & \GTpair{54.7}{11.82} & \GTpair{520.5}{160.01} & \GTpair{40.4}{6.23} & \GTpair{470.2}{2.93} & \GTpair{10.2}{0.24} & \GTpair{303.2}{5.18} & \GTpair{19.3}{0.82} \\
DPVO~\cite{DPVO} & \GTpair{106.3}{\underline{1.04}} & \GTpair{3.5}{0.25} & \GTpair{163.5}{1.71} & \GTpair{4.4}{0.31} & \GTpair{412.9}{10.81} & \GTpair{8.8}{0.97} & \GTpair{\textbf{45.3}}{5.06} & \GTpair{\underline{9.5}}{0.53} & \GTpair{159.8}{2.05} & \GTpair{3.2}{0.21} & \GTpair{76.2}{1.52} & \GTpair{2.4}{0.16} \\
\midrule
DPVO+ROS2-InEKF & \GTpair{58.8}{2.11} & \GTpair{3.1}{0.28} & \GTpair{45.5}{1.23} & \GTpair{\underline{1.9}}{0.31} & \GTpair{53.9}{2.16} & \GTpair{\textbf{1.8}}{0.28} & \GTpair{65.9}{4.68} & \GTpair{9.6}{0.53} & \GTpair{86.5}{2.18} & \GTpair{2.2}{0.29} & \GTpair{23.9}{1.23} & \GTpair{\underline{1.7}}{0.16} \\
DPVO+InEKF & \GTpair{42.5}{1.34} & \GTpair{\underline{2.9}}{0.25} & \GTpair{53.1}{1.01} & \GTpair{\underline{1.9}}{0.31} & \GTpair{35.4}{1.28} & \GTpair{\underline{2.3}}{0.24} & \GTpair{58.5}{4.57} & \GTpair{9.7}{0.53} & \GTpair{73.7}{1.23} & \GTpair{2.1}{0.20} & \GTpair{28.5}{1.29} & \GTpair{\underline{1.7}}{0.16} \\

DROID+InEKF & \GTpair{49.0}{\underline{1.04}} & \GTpair{3.2}{0.27} & \GTpair{88.2}{1.48} & \GTpair{2.5}{0.32} & \GTpair{38.5}{1.15} & \GTpair{2.5}{0.30} & \GTpair{52.3}{3.71} & \GTpair{\underline{9.5}}{0.53} & \GTpair{124.1}{2.51} & \GTpair{3.1}{0.22} & \GTpair{69.2}{2.71} & \GTpair{2.6}{0.23} \\
DROID+ROS2-InEKF & \GTpair{72.9}{2.31} & \GTpair{5.6}{0.46} & \GTpair{71.0}{2.07} & \GTpair{2.3}{0.33} & \GTpair{63.6}{1.87} & \GTpair{3.0}{0.41} & \GTpair{68.1}{6.92} & \GTpair{9.8}{0.54} & \GTpair{210.7}{3.68} & \GTpair{4.6}{0.49} & \GTpair{90.7}{3.50} & \GTpair{3.8}{0.42} \\

\rowcolor{GTShade}
\textbf{DPVO+Ours} & \GTpair{\underline{26.5}}{1.32} & \GTpair{\textbf{2.8}}{0.25} & \GTpair{\underline{21.5}}{1.10} & \GTpair{\textbf{1.7}}{0.31} & \GTpair{\underline{24.6}}{1.22} & \GTpair{\textbf{1.8}}{0.23} & \GTpair{45.7}{4.57} & \GTpair{9.6}{\underline{0.52}} & \GTpair{\textbf{28.6}}{1.15} & \GTpair{\textbf{1.7}}{0.20} & \GTpair{\underline{8.8}}{1.04} & \GTpair{\textbf{1.5}}{0.16} \\

\rowcolor{GTShade}
\textbf{DROID+Ours} & \GTpair{\textbf{19.7}}{\textbf{0.51}} & \GTpair{3.1}{0.26} & \GTpair{\textbf{13.9}}{0.83} & \GTpair{2.2}{0.34} & \GTpair{\textbf{21.5}}{\textbf{0.84}} & \GTpair{2.4}{0.24} & \GTpair{47.8}{\underline{3.47}} & \GTpair{9.7}{\underline{0.52}} & \GTpair{\underline{29.0}}{1.38} & \GTpair{\underline{1.9}}{0.22} & \GTpair{\textbf{7.8}}{0.84} & \GTpair{\underline{1.7}}{\underline{0.14}} \\
\bottomrule
\end{tabular}
}
\endgroup
\end{table*}

\subtitle{State Encoder.}
Since the same command can produce different motion depending on the state of the robot, our state encoder combines $N_h$ historical poses $H_{t_0}$, sampled at intervals of $\Delta t$ and expressed relative to the pose at $t_0$, with the initial velocity $v_0$ and joint states $(q_{t_0},\dot{q}_{t_0})$ to characterize the window's starting condition. $q_{t_0}$ and $\dot{q}_{t_0}$ denote joint angles and velocities, respectively. Together with the first-interval motion input $\{\bar{v}_{\Delta t}, \bar{\omega}_{\Delta t},\Delta t\}$, the encoded initial state is used to initialize the recurrent hidden state as:
\begin{equation}
h_{t_0}=\varepsilon_s(H_{t_0},v_0,
q_{t_0},\dot{q}_{t_0},\bar{v}_{\Delta t},\bar{\omega}_{\Delta t},\Delta t),
\end{equation}
where $\bar{v}_{\Delta t}$ denotes the linear component of the $\mathrm{SE}(3)$ logarithm of the integrated command motion, normalized by $\Delta t$, while $\bar{\omega}_{\Delta t}=\frac{\operatorname{Log}(R_{\Delta t})}{\Delta t}$ represents the equivalent angular velocity obtained from gyro integration. The state encoder $\varepsilon_s(\cdot)$ is implemented as an MLP. 

\subtitle{Execution Encoder.}
To capture how commanded motion is executed within each interval, our execution encoder combines joint-angle and joint-velocity sequences $(q_{\Delta t},\dot{q}_{\Delta t})$ with the command sequence $C_{\Delta t}$ to extract an execution feature $f_{\Delta t}$, which can be formulated as:
\begin{equation}
f_{\Delta t}=\varepsilon_e\!\left(q_{\Delta t},\dot{q}_{\Delta t},C_{\Delta t}\right),
\end{equation}
where $C_{\Delta t}$ contains the commanded linear and angular velocities during the interval. The execution encoder $\varepsilon_e(\cdot)$ consists of an MLP followed by a GRU, where the MLP embeds concatenated individual observations and the GRU aggregates these embeddings in temporal order to obtain $f_{\Delta t}$ for the recurrent motion module.

\subtitle{Recurrent Motion Module.}
While commands provide a prior for future motion, our recurrent module uses observed joint motion to learn corrections for both discrepancies between commanded and executed motion and errors in gyro-integrated rotation. Taking $t_0$ as the window anchor, the module advances in steps of $\Delta t$ and predicts a motion correction for each interval $(t_{n-1},t_n]$ as its observations become available. Starting from $h_{t_0}$, it combines the current execution feature $f_{\Delta t}$ and motion input $u_{\Delta t}=(\bar{v}_{\Delta t},\bar{\omega}_{\Delta t},\Delta t)$ with the previous residual and velocity predictions to update the hidden state as:
\begin{equation}
x_{t_n}=MLP\left(
[f_{\Delta t},u_{\Delta t},r_{t_{n-1}},v_{t_{n-1}},\omega_{t_{n-1}}]\right).
\end{equation}
The GRU then updates $h_{t_n}$ from $x_{t_n}$ and $h_{t_{n-1}}$, and is finally mapped by two independent MLP heads to the current residual ${\Delta\theta_{\Delta t},\Delta T_{\Delta t}}$ and endpoint velocity state ${v_{t_n},\omega_{t_n}}$.

\subtitle{Command-Conditioned Update Module.}
Integrating the commanded twist on $\mathrm{SE}(3)$ yields a translation increment $T_{\Delta t}$, while integrating gyroscope measurements on $\mathrm{SO}(3)$ yields a rotation increment $R_{\Delta t}$. For each interval, we combine these increments with the predicted corrections $(\Delta T_{\Delta t},\Delta \theta_{\Delta t})$ to update the pose as:
\begin{equation}
T_{t_n}=T_{t_{n-1}}+R_{t_{n-1}}
\left(T_{\Delta t}+R_{\Delta t}\Delta T_{\Delta t}\right),
\end{equation}
\begin{equation}
R_{t_n}=R_{t_{n-1}}R_{\Delta t}\Delta R_{\Delta t},
\end{equation}
where $\Delta R_{\Delta t}=\operatorname{Exp}(\varDelta \theta{\Delta t})\in\mathrm{SO}(3)$, mapping $\varDelta \theta_{\Delta t}\in\mathbb{R}^3$ to a rotation matrix via the exponential map. The rotation terms transform the translation increments into the reference frame at $t_0$. Starting from $T_{t_0}=0$ and $R_{t_0}=I$, the output in $t_n$ is ${o_{t_n}=\{T_{t_n},R_{t_n},v_{t_n},\omega_{t_n}\}}$ and these updates recursively produce the pose sequence $O_{t_0}=\{o_{t_n}\}_{n=1}^N$.

\subsection{Network Training and Inference}
We train CoKIO using motion windows of $N$ steps with step size $\Delta t$. Within a window, the network feeds back its own residual and velocity predictions and recursively composes poses through the update module. Thus, we  supervise each output state $o_{t_n}$ against its reference $\hat{o}_{t_n}$, formulated as:
\begin{equation}
\mathcal{L}=\frac{1}{N}\sum_{n=1}^{N}
\ell(o_{t_n},\hat{o}_{t_n})
+\lambda_1(\lambda_2\ell_{T,N}+\lambda_3\ell_{R,N})
+\lambda_4\ell_{\mathrm{reg}},
\end{equation}
\begin{equation}
\ell(o_{t_n},\hat{o}_{t_n})
=\lambda_2\ell_{T,n}+\lambda_3\ell_{R,n}+\lambda_5\ell_{\mathrm{vel},n},
\end{equation}
where $\ell_{T,n},\ell_{R,n},\ell_{\mathrm{vel},n}$ denote the translation, rotation, and velocity losses, respectively, formulated as:
\begin{equation}
\ell_{T,n}=\frac{1}{3} \|T_{t_n}-\hat{T}_{t_n}\|_2^2,
\end{equation}
\begin{equation}
\ell_{R,n}=\frac{1}{3} \|\operatorname{Log}(R_{t_n}^{\top}\hat{R}_{t_n})\|_2^2,
\end{equation}
\begin{equation}
\ell_{\mathrm{vel},n}=\frac{1}{6}\Bigl(
\|v_{t_n}-\hat{v}_{t_n}\|_2^2+
\|\omega_{t_n}-\hat{\omega}_{t_n}\|_2^2\Bigr).
\end{equation}
The endpoint pose is emphasized, while $\ell_{\mathrm{reg}}$ averages squared rotation-vector corrections $\Delta\theta_{\Delta t}$ after normalization by their training-set residual standard deviations:
\begin{equation}
\ell_{\mathrm{reg}}=\frac{1}{3N}\sum_{n=1}^{N}
\left\|\Delta\theta_{\Delta t}^{(n)}\oslash s_{\mathrm{rot}}\right\|_2^2,
\end{equation}
where $\Delta\theta_{\Delta t}^{(n)}$ denotes the rotation correction vector for the $n$-th interval, $s_{\mathrm{rot}}$ contains the component-wise standard deviations of the rotation residuals computed offline from the training data, and $\oslash$ denotes component-wise division. $\lambda_1,\lambda_2,\lambda_3,\lambda_4, \lambda_5$ are hyperparameters. When training, the historical poses $H_{t_0}$ are sampled from GT and an initial velocity state $v_0$ is from the training-time onboard state estimator. During inference, we use the integrated-IMU measurement as the initial historical pose and velocity, while the consequential pose and velocity are from the model.

\subsection{Integration into Visual Bundle Adjustment}
CoKIO provides metric motion constraints from commands, IMU measurements, and joint states to recover monocular VO scale and reduce VO/VIO drift. As shown in Fig.~\ref{fig:pipeline} (e), we augment the native backend factor $f_{\mathrm{BA}}$ with translation and rotation factors $f_{\mathrm{T},ij}$ and $f_{\mathrm{R},ij}$ between adjacent camera poses $P_{t_i}$ and $P_{t_j}$.

For monocular VO, we initialize the metric unit conversion from CoKIO motion. Camera translations are converted to meters before applying the fixed camera-to-body extrinsics, yielding poses $(\bar{T}_{t_i},\bar{R}_{t_i})$ and $(\bar{T}_{t_j},\bar{R}_{t_j})$. Expressed in the body frame at $t_i$, we compare their relative motion with the fixed CoKIO measurements $(T_{ij},R_{ij})$ as
\begin{equation}
r_{T,ij}=\bar{R}_{t_i}^{\top}(\bar{T}_{t_j}-\bar{T}_{t_i})-T_{ij},
\end{equation}
\begin{equation}
r_{R,ij}=\operatorname{Log}\!\left(R_{ij}^{\top}\bar{R}_{t_i}^{\top}\bar{R}_{t_j}\right),
\end{equation}
where $\operatorname{Log}$ maps a rotation matrix to its rotation vector. The added factors convert the residuals into robust costs as
\begin{equation}
f_{k,ij}=\rho_k\!\left(r_{k,ij}^{\top}\Omega_{k,ij}r_{k,ij}\right),
\qquad k\in\{T,R\},
\end{equation}
where $\Omega_{k,ij}$ is a prescribed weighting matrix and $\rho_k$ is a Huber loss~\cite{huber}. The added factors penalize these residuals with robust costs, giving the joint objective
\begin{equation}
\mathcal{E}=f_{\mathrm{BA}}+\sum_{(i,j)}\bigl(\lambda_T f_{\mathrm{T},ij}+\lambda_R f_{\mathrm{R},ij}\bigr).
\end{equation}
BA jointly refines poses and inverse depths while keeping the CoKIO measurements fixed.

%% file: sec/4_exp.tex
\section{Experiments}\label{sec:experiments}

\begin{figure*}
    \centering
        \includegraphics[width=\linewidth]{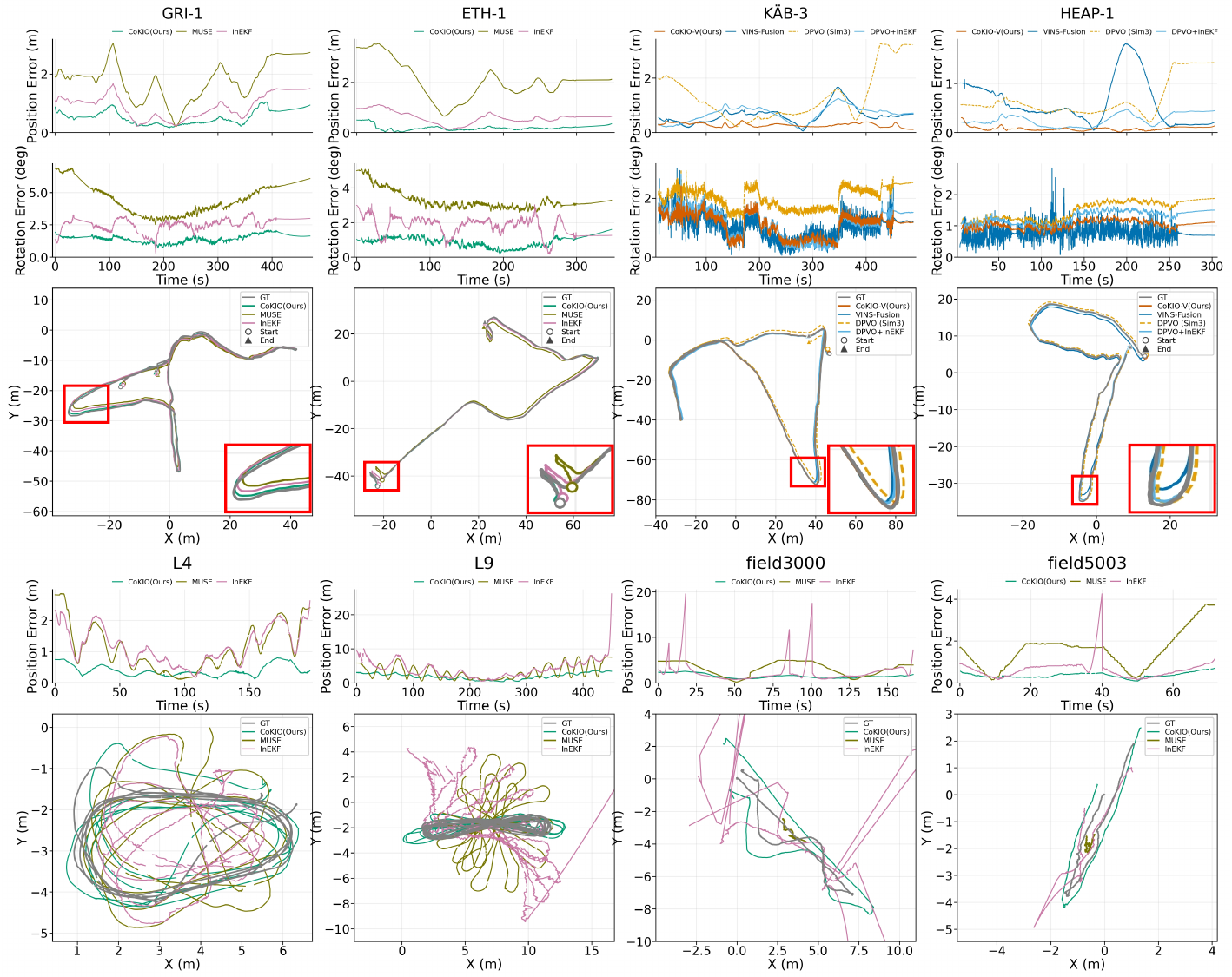}
     \caption{Qualitative comparisons on GrandTour~\cite{GrandTour} and Go2~\cite{GO2-dataset}. For GrandTour (top three rows), each column plots time-varying position/rotation error and estimated XY trajectories against GT. Red boxes mark inset zoom regions. CoKIO is compared with MUSE~\cite{MUSE} and InEKF~\cite{inekf} on GRI-1 and ETH-1, while CoKIO-V is compared with VINS-Fusion~\cite{VINS-Fusion}, DPVO~\cite{DPVO}, and DPVO+InEKF on K"AB-3 and HEAP-1. DPVO uses Sim(3) alignment. For Go2 (bottom two rows), each column plots position error over time and XY trajectories for indoor L4, L9 and outdoor field3000, field5003, comparing CoKIO with MUSE and InEKF. }
\label{fig:qualitative}
\end{figure*}

\subsection{Experimental Setup}
\subtitle{Evaluation Datasets.} We evaluate on two quadruped robot datasets: GrandTour~\cite{GrandTour}, collected with ANYmal, and Go2~\cite{GO2-dataset}, collected with Unitree Go2. We use both datasets for KIO evaluation and additionally evaluate visual fusion on GrandTour. Since the official GrandTour test ground truth (GT) is withheld and its benchmark omits orientation metrics, we construct our own split with 32 training sequences and six available test sequences to evaluate both translation and rotation. We also report results on the official benchmark in the supplementary material. For Go2, we train on seven indoor sequences with 6-DoF pose GT and evaluate on the remaining two indoor sequences and all 18 outdoor sequences. The evaluation uses GNSS position references and reports only translational metrics, as independent orientation GT of Outdoor sequence is unavailable.

\subtitle{Metrics.} For GrandTour, we report absolute trajectory error (ATE), absolute rotation error (ARE), and relative translation and rotation errors over 1s intervals ($\mathrm{RPE}_{1\mathrm{s}}$ and $\mathrm{RRE}_{1\mathrm{s}}$), all as per-sequence RMSE. Translation and rotation errors are reported in centimeters and degrees, respectively. For Go2, we report mean ATE and the RMSE of the differences between estimated and reference displacement magnitudes over one-second intervals $E_{1\mathrm{s}}^{\mathrm{dist}}$, separately for indoor and outdoor sequences.

\begin{table}[t]
    \centering
    \caption{Results on Go2 dataset~\cite{GO2-dataset}. Values are per-sequence RMSEs averaged over 2 indoor and 18 outdoor test sequences, respectively. ATE and $E_{1\mathrm{s}}^{\mathrm{dist}}$ are reported in cm. Lower is better.}
    \label{tab:go2_results}
    \small
    \setlength{\tabcolsep}{3pt}
    \begin{tabular}{lcccc}
        \toprule
        & \multicolumn{2}{c}{Indoor} & \multicolumn{2}{c}{Outdoor} \\
        \cmidrule(lr){2-3} \cmidrule(lr){4-5}
        Method & ATE$\downarrow$ & $E_{1\mathrm{s}}^{\mathrm{dist}} \downarrow$ & ATE$\downarrow$ & $E_{1\mathrm{s}}^{\mathrm{dist}} \downarrow$ \\
        \midrule
        ROS2-InEKF~\cite{inekf}  & \underline{216.79} & 4.95 & 381.87 & 10.51 \\
        InEKF~\cite{inekf} & 308.95 & 32.30 & 8251.44 & 3354.32 \\
        MUSE~\cite{MUSE} & 258.58 & \textbf{1.04}  & \underline{362.09} & \underline{10.31} \\
        Cerberus2.0~\cite{Cerberus2} & 315.09 & 19.29 & 424.62 & 13.03 \\
        Ours(CoKIO) & \textbf{126.98} & \underline{2.03} & \textbf{250.53} & \textbf{7.59} \\
        \bottomrule
    \end{tabular}
\end{table}

\subtitle{Baselines.} 
We compare our CoKIO against KIO baselines including MUSE~\cite{MUSE}, InEKF~\cite{inekf} variants, the Standard Single-IMU Proprioceptive Odometry of Cerberus 2.0~\cite{Cerberus2}, CAPO~\cite{CAPO} and on-board ANYmal state estimator~\cite{ANYmal}. Due to lack of source code for Legolas~\cite{Legolas}, we cannot report its results. For GrandTour dataset, we additionally compare with Monocular VIO methods including R-VIO2~\cite{R-VIO2}, ROVIO~\cite{ROVIO}, OpenVINS~\cite{OpenVINS}, VINS-Fusion~\cite{VINS-Fusion}, DynaVINS~\cite{DynaVINS}, DBA-Fusion~\cite{DBA-Fusion} and BotVIO~\cite{BotVIO}, Monocular VO methods including DROID-SLAM~\cite{DROID-SLAM}, cuVSLAM-Mono~\cite{cuVSLAM}, and DPVO~\cite{DPVO}. InEKF variants including InEKF and ROS2-InEKF, which deployed by iit-DLSlab. We use the front-center RGB image sequence as input for VO and VIO methods, and use the ANYMal IMU for all methods. Moreover, to assess the effectiveness of CoKIO as a motion prior for visual odometry, we integrate InEKF, ROS2-InEKF and CoKIO estimates with DPVO and DROID, yielding DPVO+InEKF/ROS2-InEKF/Ours, DROID+InEKF/ROS2-InEKF/Ours, respectively. CoKIO-V denotes  DPVO+Ours. Trajectories are evaluated at the prism reference point with global $\mathrm{SE}(3)$ alignment, except for VO methods using $\mathrm{Sim}(3)$ alignment. 

\begin{figure}
    \centering
    \includegraphics[width=\linewidth]{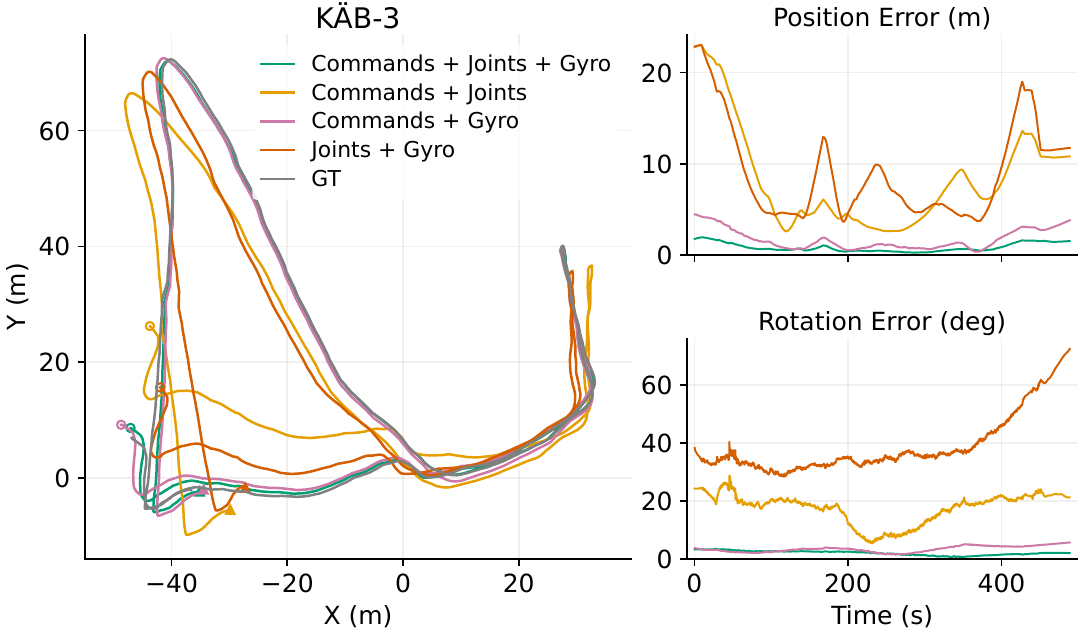}
    \caption{Visualization of ablation study. Position and rotation errors over time are shown in the right column.}
    \label{fig:ablation}
\end{figure}

\subtitle{Implementation Details.}
We train CoKIO on NVIDIA RTX 4090 GPUs using AdamW with a batch size of 256, a learning rate of $3\times10^{-5}$, and a weight decay of $10^{-4}$. The execution encoder GRU and recurrent motion module use hidden dimensions of 128 and 768, respectively. We set $N_h=3$, $N=30$ and $\Delta t=0.1s$, corresponding to a 3s motion window for recursive estimation. The loss weights are $\lambda_1=2$, $\lambda_2=1$, $\lambda_3=5$, $\lambda_4=10^{-3}$, and $\lambda_5=0.1$. During training, reference-derived pose histories and onboard velocity estimates provide the initial context, with small perturbations applied to improve robustness to inference-time feedback errors. During inference, the first 0.2\,\text{s} of history is initialized through IMU integration. We fuse current-pose estimates from windows anchored $0.1$–$3.0s$ earlier using weights inversely proportional to their elapsed horizons. Translations are averaged using these weights, while the weighted rotation average is projected onto $\mathrm{SO}(3)$.

\subsection{Main Results}
\subtitle{GrandTour Dataset.}
As shown in Table~\ref{tab:grandtour_six_across}, CoKIO achieves the lowest ATE and $\mathrm{RRE}_{1\mathrm{s}}$ among the KIO baselines on all six reported sequences, combining accurate global translation estimates with consistent local rotation estimates. The largest reduction in reported ATE relative to the second-best KIO result is 73.3\% on HEAP-1, where CoKIO achieves 23.7 cm compared with 88.8 cm for the onboard ANYmal estimator. For visual fusion, CoKIO supplies metric scale initialization together with relative translation and rotation constraints. With DPVO as the common visual backend, CoKIO-V achieves lower ATE than both DPVO+InEKF and DPVO+ROS2-InEKF on all six reported sequences. On the longest sequence K\"AB-3, its ATE is 28.6 cm compared with 73.7 cm for the stronger competing fusion baseline, corresponding to a 61.2\% reduction in reported ATE, which demonstrating the effectiveness of CoKIO-derived metric motion priors for visual estimation. Moreover, DPVO+Ours and DROID+Ours achieves lower ATE than every standalone KIO and monocular VIO baseline on all six sequences, highlighting the value of combining visual observations with learned metric motion constraints for global translation accuracy.

\subtitle{Go2 Dataset.}
As shown in Table~\ref{tab:go2_results}, CoKIO achieves the lowest ATE among the compared methods on both the indoor and outdoor test sets, demonstrating the effectiveness of our framework across different quadruped embodiments with platform-specific training. CoKIO achieves the lowest indoor ATE of 126.98 cm, improving upon the strongest baseline, ROS2-InEKF, by 41.4\%. Moreover, CoKIO generalizes from indoor training to outdoor test without fine-tuning and achieves 30.8\% lower ATE and 26.4\% lower $E_{1\mathrm{s}}^{\mathrm{dist}}$ than MUSE outdoors,  which supports the model's ability to transfer from indoor training environments to outdoor scenarios on the same robot platform.

\subtitle{Qualitative Results.}
Fig.~\ref{fig:qualitative} presents qualitative comparisons on GrandTour and Go2. On GRI-1 and ETH-1, CoKIO generally achieves lower position and rotation errors than MUSE and InEKF. On K\"{A}B-3 and HEAP-1, CoKIO-V generally yields lower position errors than the visual and fusion baselines and follows GT more closely around the highlighted turns, while maintaining rotation errors comparable to VINS-Fusion, while DPVO still exhibits drift despite Sim(3) alignment. On Go2, CoKIO generally achieves lower position errors and closer agreement with GT on indoor and outdoor sequences, with fewer large error excursions than MUSE and InEKF.

\begin{table}[t]
    \centering
    \caption{Results of integrating CoKIO with VO and VIO methods on GrandTour, averaged equally over six evaluation sequences. ``+ CoKIO'' adds CoKIO to the corresponding backend and \textbf{bold} indicate improvements over the corresponding baseline. Native VO baselines use Sim(3) alignment and all other rows use SE(3). ATE and RPE$_{1s}$ are in cm, while ARE and RRE$_{1s}$ are in degrees.}
    \label{tab:backend_c11_comparison}
    \begingroup
    \small
    \setlength{\tabcolsep}{3pt}
    \renewcommand{\arraystretch}{1.08}
    \begin{tabular}{llcccc}
        \toprule
        Class & Method & ATE & ARE & RPE$_{1s}$ & RRE$_{1s}$ \\
        \midrule
        & $\pi^3_{MOS}$-SLAM~\cite{pi3mos}
            & 254.1 & 5.71 & 12.1 & 0.51 \\
        \rowcolor{GTShade}
        & \hspace{0.8em}\textbf{+ CoKIO}
            & \textbf{55.6} & \textbf{2.10} & \textbf{3.6} & \textbf{0.28} \\
        \addlinespace[3pt]

        & DPVO~\cite{DPVO}
            & 160.7 & 3.70 & 5.3 & 0.41 \\
        \rowcolor{GTShade}
        & \hspace{0.8em}\textbf{+ CoKIO}
            & \textbf{25.9} & \textbf{1.74} & \textbf{3.2} & \textbf{0.28} \\
        \addlinespace[3pt]

        & DROID-SLAM~\cite{DROID-SLAM}
            & 1034.2 & 35.90 & 49.2 & 2.18 \\
        \rowcolor{GTShade}
        \multirow{-6}{*}{VO}
        & \hspace{0.8em}\textbf{+ CoKIO}
            & \textbf{23.3} & \textbf{1.31} & \textbf{3.5} & \textbf{0.29} \\
        \addlinespace[3pt]
        \midrule

        & VINS-Fusion~\cite{VINS-Fusion}
            & 65.9 & 2.46 & 5.4 & 0.49 \\
        \rowcolor{GTShade}
        & \hspace{0.8em}\textbf{+ CoKIO}
            & \textbf{36.8} & \textbf{2.20} & \textbf{4.5} & 0.52 \\
        \addlinespace[3pt]

        & Basalt~\cite{basalt}
            & 325.0 & 2.72 & 20.6 & 0.32 \\
        \rowcolor{GTShade}
        & \hspace{0.8em}\textbf{+ CoKIO}
            & \textbf{32.5} & \textbf{1.76} & \textbf{3.4} & \textbf{0.30} \\
        \addlinespace[3pt]

        & FoundationVIO~\cite{FoundationVIO}
            & 523.7 & 4.18 & 16.4 & 0.50 \\
        \rowcolor{GTShade}
        \multirow{-6}{*}{VIO}
        & \hspace{0.8em}\textbf{+ CoKIO}
            & \textbf{75.0} & \textbf{2.70} & \textbf{5.0} & \textbf{0.49} \\
        \bottomrule
    \end{tabular}
    \endgroup
\end{table}


\subsection{Integration with VO and VIO Methods}
Table~\ref{tab:backend_c11_comparison} evaluates CoKIO as a motion prior module for monocular VO and metric VIO backends using the same processing pipeline as CoKIO-V. For monocular VO, CoKIO provides metric motion priors to recover scale and constrain drift. The native VO baselines use Sim(3) alignment, whereas the augmented systems use SE(3) alignment. Despite the scale correction applied to the baselines, CoKIO substantially improves the accuracy of DPVO, $\pi^3_{\mathrm{MOS}}$-SLAM and DROID-SLAM, suggesting improvements in trajectory geometry beyond global scale correction alone. For VIO, CoKIO reduces ATE, ARE, and translational RPE across all three backends, indicating that its motion priors provide complementary constraints even when metric scale is already estimated.

\begin{table}[t]
\centering
\caption{Ablation study of different motion prior inputs, averaged equally over GrandTour~
\cite{GrandTour} test dataset. ATE and RPE$_{1s}$ are in cm and ARE and RRE$_{1s}$ are in degrees ($^\circ$). The \textbf{best} is bold.}
\label{tab:ablation}
\setlength{\tabcolsep}{5pt}
\renewcommand{\arraystretch}{1.15}
\resizebox{\columnwidth}{!}{%
\begin{tabular}{@{}ccc|cccc@{}}
\toprule
Commands & Joints & Gyro & ATE$\downarrow$ & ARE$\downarrow$ & RPE$_{1s}$ $\downarrow$ & RRE$_{1s}$ $\downarrow$\\
\midrule
 & \checkmark & \checkmark & 523.8 & 20.43 & 6.0 & 1.48 \\
\checkmark & \checkmark & & 571.5 & 22.96 & 4.0 & 1.09 \\
\checkmark & & \checkmark & 172.7 & 7.11 & 7.3 & 0.20 \\
\checkmark & \checkmark & \checkmark & \textbf{50.4} & \textbf{2.17} & \textbf{3.7} & \textbf{0.19} \\
\bottomrule
\end{tabular}%
}
\end{table}

\subsection{Ablation Study}
Table~\ref{tab:ablation} compares four motion-prior input configurations on GrandTour~\cite{GrandTour}, reporting averages of per-sequence ATE, ARE, $\mathrm{RPE}_{1\mathrm{s}}$, and $\mathrm{RRE}_{1\mathrm{s}}$ over the six evaluation sequences. Fig.~\ref{fig:ablation} further compares the estimated trajectories and time-varying position and rotation errors on K\"AB-3.

\subtitle{Command Prior.} 
Without command inputs, the network predicts translation directly rather than a residual correction to the command-derived translation prior. Comparing the first and last rows, omitting commands increases ATE from 50.4 to 523.8\,cm and ARE from $2.17^{\circ}$ to $20.43^{\circ}$, with higher relative errors as well. On K\"AB-3, the configuration without commands exhibits large trajectory deviations and increasing rotation errors toward the end, whereas the full configuration remains closer to the reference. These results highlight the importance of commands as priors for future motion prediction and the need to refine the resulting predictions using joint and inertial measurements.

\subtitle{Joint Information.}
Joint measurements contribute substantially to translation accuracy, where removing them increases ATE from 50.4 to 172.7,cm and \(\mathrm{RPE}_{1\mathrm{s}}\) from 3.7 to 7.3,cm. In contrast, short-term rotation consistency is largely preserved, with \(\mathrm{RRE}_{1\mathrm{s}}\) changing only slightly from \(0.19^{\circ}\) to \(0.20^{\circ}\). The K"AB-3 visualization likewise shows larger position deviations without joint inputs, highlighting their critical role in refining translation estimates beyond the basic command and gyroscope priors.

\subtitle{Gyroscope Measurements.}
As shown by the second and fourth rows of Table~\ref{tab:ablation} and the trajectories in Fig.~\ref{fig:ablation}, omitting gyroscope measurements degrades all four metrics, highlighting their importance for accurate orientation and overall trajectory estimation. In contrast, both configurations combining commands with gyroscope measurements maintain relatively low rotation errors, while including all three inputs further improves position accuracy.

%% file: sec/5_conclusion.tex
\section{Conclusion}\label{Conclusion}
We presented CoKIO, a command-conditioned odometry framework learning execution-dependent corrections for command-integrated translation and gyro-integrated rotation. Its 6-DoF pose estimates support standalone odometry and provide metric relative-motion constraints for visual optimization. Experiments on GrandTour and Go2 datasets show improved standalone accuracy, including indoor-to-outdoor generalization on Go2 without fine-tuning, while integration with six VO/VIO backends consistently lowers mean ATE. Ablation studies confirm the complementary roles of motion commands, joint observations, and gyroscope measurements. These findings show refining explicit motion priors with execution feedback strengthens proprioceptive odometry and complements visual estimation.

%% file: sec/llm.tex
\section{LLM Usage Statement}
Large Language Models (LLMs) including OpenAI ChatGPT were used to aid in the writing and polishing of the manuscript. Specifically, we used ChatGPT to assist in refining the language, improving readability and generating the robot example in pipeline Figure. The authors take full responsibility for the content of the manuscript, including any text generated or polished by the LLM. We have ensured that the LLM-generated text adheres to ethical guidelines and does not contribute to plagiarism or scientific misconduct.